\pdfoutput=1
\documentclass[letterpaper]{article}
\usepackage[preprint]{aaai2027}
\copyrighttext{Accepted at the AAAI Conference on Artificial Intelligence (\mbox{AAAI-27}). This extended version includes the technical appendix.}

\usepackage[hyphens]{url}
\usepackage{graphicx}
\usepackage{natbib}
\usepackage{caption}
\usepackage{booktabs}
\usepackage{amsmath,amssymb}
\usepackage{multirow}
\usepackage{xcolor}
\usepackage{tabularx}
\usepackage{algorithmic}
\usepackage{algorithm}

\newcommand{\PolicyName}{$\pi_{0.5}$}
\newcommand{\KCand}{8}
\newcommand{\ChunkSteps}{50}
\newcommand{\FeatDim}{416}
\newcommand{\PoolRecords}{17{,}196}

\newcommand{\FrontierEvalN}{2{,}000}
\newcommand{\FrontierStageAcc}{90.85}
\newcommand{\FrontierExactMatch}{86.3}

\newcommand{\RTDecisionsPerEp}{7.4}

\newcommand{\CmpRTBase}{43.5}
\newcommand{\CmpRTVGPSSoftmax}{42.0}
\newcommand{\CmpRTVGPSAnchor}{52.5}
\newcommand{\CmpRTRAC}{52.0}
\newcommand{\CmpRTBaseCount}{87/200}
\newcommand{\CmpRTVGPSSoftmaxCount}{84/200}
\newcommand{\CmpRTVGPSAnchorCount}{105/200}
\newcommand{\CmpRTRACCount}{104/200}
\newcommand{\CmpRTVGPSSoftmaxDelta}{-1.5}
\newcommand{\CmpRTVGPSAnchorDelta}{+9.0}
\newcommand{\CmpRTRACDelta}{+8.5}

\newcommand{\CmpCalvinBase}{3.65}
\newcommand{\CmpCalvinVGPSSoftmax}{4.02}
\newcommand{\CmpCalvinVGPSAnchor}{3.93}
\newcommand{\CmpCalvinRAC}{3.87}

\newcommand{\CmpCalvinVGPSSoftmaxDelta}{+0.37}
\newcommand{\CmpCalvinVGPSAnchorDelta}{+0.28}
\newcommand{\CmpCalvinRACDelta}{+0.22}
\newcommand{\CmpCalvinVGPSSoftmaxDeltaCI}{[+0.27,\,+0.45]}
\newcommand{\CmpCalvinVGPSAnchorDeltaCI}{[+0.20,\,+0.35]}
\newcommand{\CmpCalvinRACDeltaCI}{[+0.15,\,+0.28]}
\newcommand{\CmpCalvinVGPSSoftmaxSignFlipP}{0.0001}
\newcommand{\CmpCalvinVGPSAnchorSignFlipP}{0.0001}
\newcommand{\CmpCalvinRACSignFlipP}{0.0001}

\newcommand{\LTenBase}{93.0}
\newcommand{\LTenCritic}{97.5}
\newcommand{\LTenOracle}{99.0}

\newcommand{\CalvinChains}{1{,}200}
\newcommand{\CalvinBaseChain}{3.65}
\newcommand{\CalvinBaseSubtask}{73.0}
\newcommand{\CalvinLenFive}{55.0}
\newcommand{\CalvinCritic}{4.08}
\newcommand{\CalvinCriticLenFive}{66.0}
\newcommand{\CalvinTypedLenOne}{93.0}
\newcommand{\CalvinTypedLenTwo}{89.0}
\newcommand{\CalvinTypedLenThree}{84.0}
\newcommand{\CalvinTypedLenFour}{76.0}
\newcommand{\CalvinRandomKLenOne}{91.0}
\newcommand{\CalvinRandomKLenTwo}{84.0}
\newcommand{\CalvinRandomKLenThree}{76.0}
\newcommand{\CalvinRandomKLenFour}{65.0}
\newcommand{\CalvinRandomKLenFive}{58.0}
\newcommand{\CalvinGapLenOne}{+2}
\newcommand{\CalvinGapLenTwo}{+5}
\newcommand{\CalvinGapLenThree}{+8}
\newcommand{\CalvinGapLenFour}{+11}
\newcommand{\CalvinGapLenFive}{+8}
\newcommand{\CalvinLenNPairedFour}{780}
\newcommand{\CalvinLenNPairedFive}{696}
\newcommand{\CalvinRandomK}{3.74}
\newcommand{\CalvinLegacyHarness}{13.1}
\newcommand{\HarnessErrorFactor}{5.57}
\newcommand{\CalvinOracleFifty}{4.30}
\newcommand{\CalvinOracleFiftyCI}{[4.02,\,4.61]}

\newcommand{\MSSftBase}{55.0}
\newcommand{\MSSftMethod}{62.0}
\newcommand{\MSSftPairedCI}{[+2.3,\,+11.9]}
\newcommand{\MSRlBase}{80.0}
\newcommand{\MSRlRandom}{64.0}
\newcommand{\MSRlRandomCount}{128/200}
\newcommand{\MSRlMethod}{86.0}
\newcommand{\MSRlPairedCI}{[+1.5,\,+11.0]}

\newcommand{\MSSFScalarUngated}{49.0}
\newcommand{\MSSFScalarGated}{54.0}
\newcommand{\MSSFTypedUngated}{50.0}
\newcommand{\MSSFTypedGated}{61.0}
\newcommand{\MSSFFactorialInteraction}{\ensuremath{+}6.0}
\newcommand{\MSSFFactorialInteractionCI}{[+1.8,\,+10.6]}
\newcommand{\MSSFFactorialInteractionP}{0.031}

\newcommand{\CmpRTVGPSSoftmaxMcNemarP}{0.55}
\newcommand{\CmpRTVGPSAnchorMcNemarP}{0.0064}
\newcommand{\CmpRTRACMcNemarP}{0.00091}
\newcommand{\MSSftPairedP}{0.016}
\newcommand{\MSRlPairedP}{0.023}

\newcommand{\RTTypedGatedP}{0.0005}
\newcommand{\RTTypedUngatedP}{0.557}
\newcommand{\RTFactorInteractionP}{0.0015}

\newcommand{\RTFourVsBinaryP}{0.0129}
\newcommand{\RTFourVsPhaseOffP}{0.0003}
\newcommand{\RTFourVsFeasOffP}{0.0042}
\newcommand{\RTRoutedVsBlindRecoveryP}{0.508}

\newcommand{\LTenMcNemarP}{0.0225}

\newcommand{\OffRandom}{31.2}
\newcommand{\OffHeuristic}{42.9}
\newcommand{\OffGroups}{56}

\newcommand{\ProbeRTLift}{$-4.3\%$}

\newcommand{\MemRetrievedPerEp}{3.2}

\newcommand{\CtxVGPSBase}{24.0}
\newcommand{\CtxVGPSMethod}{27.0}
\newcommand{\CtxRoboMonkeyBase}{49.8}
\newcommand{\CtxRoboMonkey}{56.5}
\newcommand{\CtxVLAATTCBase}{90.6}
\newcommand{\CtxVLAATTC}{94.0}
\newcommand{\CtxPreVLABase}{30.8}
\newcommand{\CtxPreVLA}{37.6}
\newcommand{\CtxMPCoTBase}{95.3}
\newcommand{\CtxMPCoT}{98.9}
\newcommand{\CtxSentinelBase}{85.2}
\newcommand{\CtxSentinel}{90.7}

\newcommand{\RTRandomK}{28.0}
\newcommand{\LTenRandomK}{89.0}

\newcommand{\RTAnchorPass}{43.5}

\newcommand{\RTConfirmN}{200}
\newcommand{\RTConfirmBase}{43.5}
\newcommand{\RTConfirmBaseCount}{87/200}
\newcommand{\RTScalarUngated}{40.0}
\newcommand{\RTScalarGated}{49.5}
\newcommand{\RTTypedUngated}{42.0}
\newcommand{\RTTypedGated}{56.5}
\newcommand{\RTConfirmOracle}{67.5}
\newcommand{\RTGateRecovery}{58.5}
\newcommand{\RTCriticGain}{15.0}%
\newcommand{\RTSelectionHeadroom}{24.0}%

\newcommand{\RTTypedGatedCI}{[$+$3.2,\,$+$10.7]}
\newcommand{\RTFactorInteraction}{$+$5.0}
\newcommand{\RTFactorInteractionCI}{[+1.2,\,+8.7]}

\newcommand{\RTBinaryPhase}{51.5}
\newcommand{\RTPhaseOff}{49.0}
\newcommand{\RTFeasOff}{50.5}
\newcommand{\RTBlindRecovery}{57.0}
\newcommand{\RTRoutedRecovery}{58.5}

\newcommand{\RTMemoryN}{1{,}000}
\newcommand{\RTMemoryOff}{59.0}
\newcommand{\RTMemoryFull}{61.1}
\newcommand{\RTMemoryShuffled}{59.1}
\newcommand{\RTMemoryRetrievalOnly}{60.3}
\newcommand{\RTMemoryGenerationOnly}{59.8}
\newcommand{\RTMemoryDelta}{$+$2.1}%
\newcommand{\RTMemoryCI}{[$+$0.4,\,$+$3.7]}%
\newcommand{\RTMemoryMcNemarP}{0.0154}%
\newcommand{\RTMemoryWilcoxonP}{0.0277}%
\newcommand{\RTMemoryShuffledP}{0.0352}%

\newcommand{\LTenDualMem}{98.0}
\newcommand{\CalvinDualMem}{4.12}
\newcommand{\CalvinDualMemLenFive}{67.0}
\newcommand{\MSSftDualMem}{63.5}
\newcommand{\MSRlDualMem}{87.0}

\newcommand{\MemMuOne}{0.966}
\newcommand{\MemMuOneCI}{[0.941,\,0.982]}
\newcommand{\MemMuZero}{0.345}
\newcommand{\MemMuZeroCI}{[0.334,\,0.355]}
\newcommand{\MemDelta}{$+$0.621}
\newcommand{\MemDeltaCI}{[0.599,\,0.643]}
\newcommand{\MemShuffleDelta}{0.0002}

\newcommand{\LTenPairedCI}{[+0.7,\,+8.4]}

\newcommand{\CalvinConfirmDelta}{$+$0.34}
\newcommand{\CalvinConfirmP}{0.001}
\newcommand{\CalvinConfirmCI}{[$+$0.22,\,$+$0.48]}

\newcommand{\OffVtwoBlind}{92.9}
\newcommand{\OffVtwoBlindCI}{[83.0,\,97.2]}
\newcommand{\OffVerdictErrUCB}{0.201}
\newcommand{\CriticalCountLower}{1}
\newcommand{\CriticalCountUpper}{3}
\newcommand{\PropFiveLower}{2.2}

\newcommand{\TaskCorrelationN}{10}

\newcommand{\ShiftMaxMMD}{0.09}

\newcommand{\DAGLLMStageAgree}{98.27}
\newcommand{\DAGLLMOrderAgree}{98.00}
\newcommand{\DAGLLMExactTask}{93.55}
\newcommand{\DAGLLMTasks}{31}
\newcommand{\DAGLLMModel}{Qwen3-4B-Instruct-2507}

\newcommand{\RTKsSixteen}{58.0}
\newcommand{\RTConfirmKtwo}{47.0}
\newcommand{\RTConfirmKfour}{54.5}

\newcommand{\ThreshSuccessLow}{52.0}
\newcommand{\ThreshSuccessSelect}{\RTTypedGated}
\newcommand{\ThreshSuccessHigh}{53.5}

\newcommand{\LTenGain}{4.5}
\newcommand{\CalibN}{300}
\newcommand{\CalibAlpha}{0.10}

\newcommand{\RTRegressRate}{4.0}

\newcommand{\LTenRegressRate}{1.0}

\newcommand{\CalvinRegressRate}{7.5}

\newcommand{\RTVerdCandProg}{702}
\newcommand{\RTVerdCandPrem}{912}
\newcommand{\RTVerdCandRed}{1{,}442}
\newcommand{\RTVerdCandInf}{402}
\newcommand{\RTVerdExecProg}{103}
\newcommand{\RTVerdExecPrem}{97}
\newcommand{\RTVerdExecRed}{182}
\newcommand{\RTVerdExecInf}{30}
\newcommand{\RTVerdProdProg}{38}
\newcommand{\RTVerdUnprodProg}{65}
\newcommand{\RTVerdProdPrem}{10}
\newcommand{\RTVerdUnprodPrem}{87}
\newcommand{\RTVerdProdRed}{25}
\newcommand{\RTVerdUnprodRed}{157}
\newcommand{\RTVerdProdInf}{3}
\newcommand{\RTVerdUnprodInf}{27}

\newcommand{\MemMuOneAgree}{341/353}
\newcommand{\MemMuOneDisagree}{12}

\newcommand{\RTRoboMonkey}{47.0}
\newcommand{\RTSafeBimanual}{51.5}
\newcommand{\LTenVGPSSoftmax}{91.0}
\newcommand{\LTenVGPSAnchor}{95.0}
\newcommand{\LTenRAC}{96.5}
\newcommand{\LTenRoboMonkey}{92.0}
\newcommand{\MSSftVGPSSoftmax}{47.0}
\newcommand{\MSSftVGPSAnchor}{55.0}
\newcommand{\MSSftRAC}{56.0}
\newcommand{\MSRlVGPSSoftmax}{72.0}
\newcommand{\MSRlVGPSAnchor}{82.0}
\newcommand{\MSRlRAC}{87.0}

\newcommand{\XCmpN}{400}
\newcommand{\XCmpOurs}{58.0}
\newcommand{\XCmpRoboMonkey}{46.0}
\newcommand{\XCmpVLAATTC}{51.5}
\newcommand{\RTRecovN}{1{,}600}
\newcommand{\RTRoutedRecoveryX}{58.3}
\newcommand{\RTBlindRecoveryX}{56.6}
\newcommand{\RTRoutedVsBlindRecoveryXDelta}{1.7}
\newcommand{\RTRoutedVsBlindRecoveryXP}{0.0013}
\newcommand{\RTRecovStatesN}{800}
\newcommand{\RTRoutedStates}{52.0}
\newcommand{\RTBlindStates}{47.3}
\newcommand{\RTRoutedStatesDelta}{4.7}
\newcommand{\RTPromptGreedyInstr}{43.5}
\newcommand{\RTPromptGreedyProg}{43.5}
\newcommand{\RTPromptVerdictInstr}{54.5}
\newcommand{\RTPromptVerdictProg}{56.5}
\newcommand{\RTFtN}{1{,}000}
\newcommand{\RTFtBase}{67.0}
\newcommand{\RTFtMethod}{70.3}
\newcommand{\LatGreedy}{80.4}
\newcommand{\LatCand}{7.4}
\newcommand{\LatFeat}{17.5}
\newcommand{\LatProg}{10.1}
\newcommand{\LatCritic}{0.8}
\newcommand{\LatMem}{8.9}
\newcommand{\LatRecov}{3.3}
\newcommand{\LatTotal}{128.4}
\newcommand{\LatOverhead}{48}
\newcommand{\LatChunkFrac}{2.4}
\newcommand{\LatTaskExtra}{0.4}
\newcommand{\JerkOurs}{3.35}
\newcommand{\JerkBase}{3.21}
\newcommand{\FrontierDeployErr}{11}
\newcommand{\FrontierHeldoutErr}{13.7}
\newcommand{\FrontierShiftProg}{17.3}
\newcommand{\FrontierShiftPrem}{11.2}
\newcommand{\FrontierKeepAnchor}{90}
\newcommand{\FrontierErrOR}{1.06}
\newcommand{\FrontierErrORCI}{[0.86,\,1.31]}
\newcommand{\RobPredOurs}{$-$0.6}
\newcommand{\RobPredBase}{$-$1.4}
\newcommand{\RobInjOurs}{$-$0.9}
\newcommand{\RobInjBase}{$-$4.5}
\newcommand{\RobTrailOurs}{$-$1.6/$-$2.6/$-$4.5}
\newcommand{\RobTrailBase}{$-$2.9/$-$4.6/$-$7.6}
\newcommand{\RobUnseen}{$-$1.1}
\newcommand{\RobUnseenTasks}{10}
\newcommand{\RobDAGExtra}{$-$0.4}
\newcommand{\RobDAGSwap}{$-$2.8}
\newcommand{\RobRefViewCur}{0.5}
\newcommand{\MemTrailGain}{$+$1.7/$+$1.9/$+$1.2}
\newcommand{\MemTrueStageGain}{$+$2.6}
\newcommand{\AuditN}{1{,}480}
\newcommand{\AuditAcc}{90.1}
\newcommand{\AuditECE}{2.3}
\newcommand{\AuditProgP}{93.3}\newcommand{\AuditProgR}{93.1}
\newcommand{\AuditPremP}{82.6}\newcommand{\AuditPremR}{85.0}
\newcommand{\AuditRedP}{93.4}\newcommand{\AuditRedR}{92.2}
\newcommand{\AuditInfP}{84.7}\newcommand{\AuditInfR}{84.0}
\newcommand{\RTSPR}{49.0}
\newcommand{\RTRoVer}{51.0}
\newcommand{\RTMGSelect}{52.0}
\newcommand{\RTUniN}{800}
\newcommand{\RTUniScalarOff}{50.1}
\newcommand{\RTUniScalarOn}{50.6}
\newcommand{\RTUniOursOff}{58.6}
\newcommand{\RTUniOursOn}{61.0}
\newcommand{\MemCurveOff}{58.6}
\newcommand{\MemCurveOn}{60.7}
\newcommand{\MemFreezeTwentyFive}{$+$1.3}
\newcommand{\MemFreezeFifty}{$+$2.2}
\newcommand{\MemFreezeHundred}{$+$3.1}
\newcommand{\MemFreezeN}{1{,}000}
\newcommand{\MemRtSGap}{1.7}
\newcommand{\RTCandPerDecision}{8.39}
\newcommand{\RTOracleRecovery}{69.0}
\newcommand{\RTNoSuccessCand}{32.5}%
\newcommand{\RTSelectionMiss}{9.0}%
\newcommand{\RTBestBaselineGain}{9.0}%

\newcommand{\PassCritic}{Pass-Critic}
\newcommand{\SysName}{\PassCritic}
\newcommand{\PGPrompt}{progress-conditioned prompt}
\newcommand{\DualMem}{Dual Memory}
\newcommand{\PARetr}{phase-aligned retrieval}
\newcommand{\CalAcc}{calibrated acceptance}
\newcommand{\best}[1]{\textbf{#1}}
\newcommand{\ctx}[1]{#1}

\newcommand{\extapp}[2]{Appendix~\ref{#1}}

\newcounter{propc}
\newcommand{\propst}[1]{\refstepcounter{propc}\paragraph{Proposition~\thepropc\ (#1).}}
\newcommand{\assum}[2]{\paragraph{Assumption #1 (#2).}}
\newcommand{\prf}{\paragraph{Proof.}}
\providecommand{\qed}{}\renewcommand{\qed}{\hfill$\square$}

\title{\PassCritic{}: A Phase-Semantic Critic with Online-to-Offline Memory\\for Deployed Vision-Language-Action Policies}

\author{
    Jianheng Hu\textsuperscript{\rm 1,}\equalcontrib,
    Yunpeng Zhang\textsuperscript{\rm 2,}\equalcontrib,
    Dongfang Xu\textsuperscript{\rm 1},
    Dalong Du\textsuperscript{\rm 2},
    Shuai Shen\textsuperscript{\rm 1,}\corresponding,
    Yang Li\textsuperscript{\rm 1,3}
}
\affiliations{
    \textsuperscript{\rm 1}School of Automation Science and Electrical Engineering, Beihang University\\
    \textsuperscript{\rm 2}SynapX\quad
    \textsuperscript{\rm 3}School of Biological Science and Medical Engineering, Beihang University
}

\begin{document}

\maketitle

\begin{abstract}
Vision-Language-Action (VLA) policies usually execute whatever a single decode proposes, so one out-of-phase action chunk can sink a long-horizon episode. Test-time selection over sampled candidate chunks offers a promising way to address this issue. However, most existing selectors compress every judgment into a single scalar score, making it difficult to determine whether a candidate should be delayed, skipped, or resampled. Moreover, judgments are discarded after use, so the same mistake may recur at the same stage in subsequent episodes. To overcome these limitations, we propose a closed-loop control framework that integrates semantic verification with experience reuse for more reliable and adaptive policy execution. Specifically, we propose a \textbf{P}h\textbf{as}e-\textbf{s}emantic \textbf{C}ritic (\textbf{Pass-Critic}), which grounds each candidate chunk in the inferred task progress and classifies it into one of four states: \emph{Progressing}, \emph{Premature}, \emph{Redundant}, or \emph{Infeasible}. Only candidates verified as Progressing and passing a calibrated acceptance test are allowed to replace the default action chunk, while the other verdicts trigger their respective recovery procedures with bounded retries. We further propose an online-to-offline dual-memory mechanism, in which online memory records recent decisions and feedback during execution, while offline memory consolidates validated experiences across episodes for phase-aware candidate evaluation and generation. Extensive experiments across four manipulation benchmarks demonstrate the effectiveness of our framework. In particular, \PassCritic{} improves the success rate of the $\pi_{0.5}$ policy by up to 15.0 percentage points, while \DualMem{} further increases the success rate of a strong controller from 59.0\% to 61.1\%. The code is available at \url{https://github.com/dreamkeeperhu/Pass-Critic}.
\end{abstract}

\section{Introduction}

Generalist vision-language-action (VLA) policies~\citep{brohan2022rt1,brohan2023rt2,octo2024,kim2024openvla,black2024pi0,pi05,liu2024rdt} typically rely on a single decoded action chunk at each decision.
However, on long-horizon manipulation, this reliance makes the pipeline brittle. A single chunk that is out of order, stale, or blocked can waste an entire episode, even when the policy could have produced a better proposal. Further training is often impractical, since it requires substantial amounts of reward-labeled data and may compromise an already validated checkpoint. A complementary line of work therefore improves such policies purely at test time, by sampling $K$ candidate chunks, judging them, and executing the most promising one~\citep{nakamoto2024vgps,kwok2025robomonkey,li2026vlaattc}.

\begin{figure}[t]
\centering
\includegraphics[width=1\columnwidth]{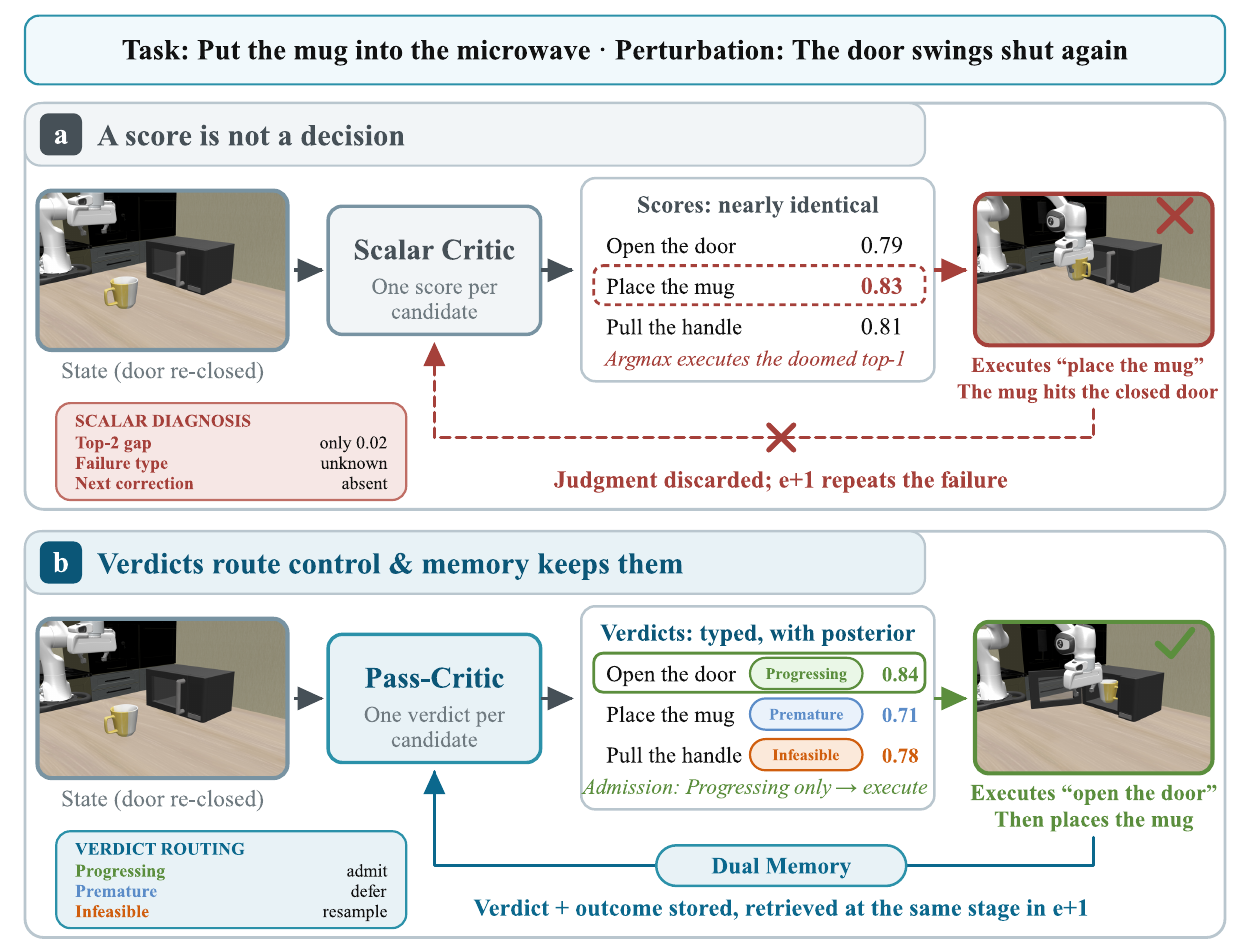}
\caption{Comparison of scalar selection and our proposed Pass-Critic. Both panels evaluate the same three candidates after the microwave door unexpectedly closes.
\emph{(a)}~The scalar critic assigns nearly identical scores to candidates requiring different control responses. It executes the highest-scoring but incorrect action, while discarding this experience and causing the same failure to recur in episode $e{+}1$. \emph{(b)}~Our \PassCritic{} identifies that \textit{`placing the mug'} is \emph{Premature} and \textit{`opening the door'} is
\emph{Progressing} ($p{=}0.84$), enabling the controller to execute the correct action, and the \DualMem{} mechanism stores these experiences for further retrieval.}
\label{fig:motivation}
\end{figure}

The judge in these systems is a critic. However, existing critics discard two pieces of valuable information that a deployed controller needs. The first is the \textbf{semantics of failure}. A scalar score can rank candidates, but it cannot tell apart failures that call for different responses. As shown in Figure~\ref{fig:motivation}(a), placing a mug is \emph{Premature} while the microwave door is still closed, \emph{Redundant} once the mug is already inside, and \emph{Infeasible} when the path to the target is blocked. The
three candidates receive nearly identical scores, yet the appropriate
responses are to wait, to skip, and to resample. A selector that only ranks cannot express these semantics. 
The second piece of valuable information is the \textbf{experience of
deployment}. Existing selectors judge every episode from scratch, so a critic that misjudges a stage repeats the same misjudgment at the same stage in all subsequent episodes, and the achievable improvement is capped by whatever the critic already knows. These limitations lead to a natural question: \emph{can a test-time controller respond to the semantic type of an error, and retain what its own deployment teaches it?}

To answer this question, we propose a closed-loop test-time control framework that integrates semantic verification with experience reuse mechanism. We first propose a Phase-semantic Critic (\textbf{\PassCritic{}}) that semantically verifies each sampled candidate before execution. Based on an estimate of the current task progress, \PassCritic{} classifies each candidate as \emph{Progressing}, \emph{Premature}, \emph{Redundant}, or \emph{Infeasible}, as illustrated in Figure~\ref{fig:motivation}(b).
These semantic judgments directly govern test-time control, where only \emph{Progressing} candidates are ranked, and the highest-ranked candidate replaces the default action only if it passes a calibrated acceptance test. When no candidate is accepted, the dominant failure category triggers a corresponding bounded recovery.
We further introduce an online-to-offline \textbf{\DualMem{}} mechanism that accumulates and reuses these judgments across episodes. During execution, an online episodic buffer records each decision together with its self-assessed outcome. At the end of each episode, these records are consolidated into an offline task-specific experience store, from which phase-aligned retrieval informs subsequent candidate evaluation and generation.

Extensive experiments on four widely used VLA benchmarks, including RoboTwin~2.0, LIBERO-10, CALVIN, and ManiSkill3 demonstrate the effectiveness of our framework. With the frozen $\pi_{0.5}$ policy, \PassCritic{} improves success rates by up to \RTCriticGain{} percentage points over greedy decoding, while \DualMem{} further boosts a strong test-time controller from \RTMemoryOff{}\% to \RTMemoryFull{}\% in sequential deployment.
Our contributions are summarized as follows:
\begin{enumerate}
\item \textbf{Phase-semantic critic.} We recast test-time action selection from scalar scoring to phase-aware semantic verification.
By translating candidate semantics into executable control decisions, the critic aligns policy behavior with the evolving requirements of task progress.
\item \textbf{Online-to-offline dual memory.} We transform transient test-time judgments into reusable cross-episode experience. Self-assessed decisions are consolidated into a task-specific memory and retrieved by phase to progressively refine candidate evaluation and generation.
\item \textbf{Consistent gains under identical budgets.} Across four manipulation benchmarks with a frozen $\pi_{0.5}$ policy, \PassCritic{} delivers the best overall performance, while \DualMem{} further improves success by \RTMemoryDelta{} percentage points in sequential deployment.
\end{enumerate}

\section{Related Work}
\label{sec:related}

\textbf{VLA Policies.} VLA policies provide strong language-conditioned manipulation~\citep{brohan2023rt2,kim2024openvla,black2024pi0,pi05,liu2024rdt}. Existing approaches to improving pretrained policies broadly follow two paradigms: additional fine-tuning and test-time intervention. The first category updates the policy weights through supervised or optimized fine-tuning~\citep{kim2025oft}, reasoning supervision~\citep{zhao2025cotvla}, or online reinforcement learning~\citep{pirl2025,rlinf2025}, which requires additional data, rewards, or optimization. The second category keeps the weights fixed and selects among sampled candidate actions. V-GPS ranks them with a scalar $Q$-value~\citep{nakamoto2024vgps}, RoboMonkey uses a scalar VLM reward~\citep{kwok2025robomonkey}, and VLA-ATTC uses pairwise preferences~\citep{li2026vlaattc}, while related systems check safety or execution status~\citep{sun2026prevla,deng2025safebimanual,li2026sentinel}.
We adopt the test-time route since it preserves the validated checkpoint and requires neither policy fine-tuning nor deployment-time supervision. This choice is complementary to fine-tuning-based approaches, as an RL-fine-tuned checkpoint can be directly used as our base policy. However, existing test-time methods typically reduce candidate assessment to a scalar score or binary decision, discarding the semantic reason why an action should be delayed, skipped, or resampled. In contrast, our \PassCritic{} preserves this phase-semantic judgment throughout ranking and control, allowing candidate admission, acceptance, and recovery to be governed by a unified decision signal.

\noindent\textbf{Memory-Based Experience Reuse.} Experience reuse has improved language agents and robot policies in several forms. Reflexion~\citep{shinn2023reflexion} stores verbal feedback, Voyager~\citep{wang2023voyager} builds a reusable skill library, and retrieval-augmented policies query demonstrations at decision time~\citep{du2023behavior}. These approaches primarily support subsequent generation or imitation using free-form reflections, reward-labeled trials, or verified trajectories. Test-time control, however, requires structured records of what was judged, at which task stage, what was executed, and whether progress followed. 
Accordingly, the proposed \DualMem{} stores structured decision histories rather than free-form reflections. It combines online episodic memory with offline task-level consolidation and retrieves phase-aligned experience to support subsequent evaluation and generation.

\begin{figure*}[t]
\centering
\includegraphics[width=1\textwidth]{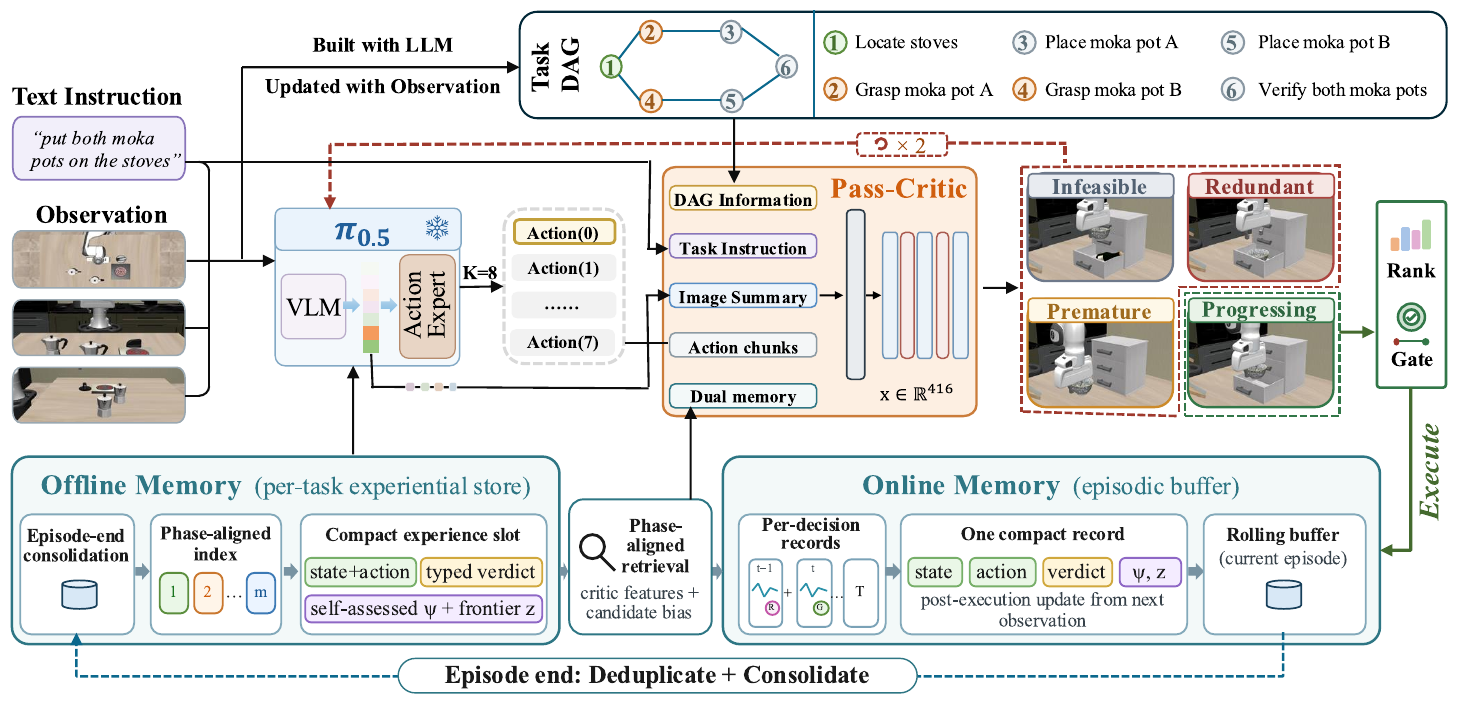}
\caption{Overview of the proposed \PassCritic{}. An LLM-derived task DAG is first constructed once for each task and progressively updated based on the current observation to identify the progress frontier $z_t$. Conditioned on the retrieved memory, the frozen $\pi_{0.5}$ decodes $K$ candidate action chunks. Given the frontier, memory, and task instruction, \PassCritic{} predicts a semantic judgment for each candidate to guide execution. The resulting outcomes are self-assessed and stored in \DualMem{}, whose phase-aligned retrieval improves subsequent judgments and candidate generation.}
\label{fig:framework}
\end{figure*}

\section{Method}
\label{sec:method}

\subsection{Problem Statement}
\label{sec:problem}

Let $\pi$ denote a frozen VLA policy that maps the current observation $o_t$ and text prompt $p_t$ to an action chunk of $H$ low-level actions. At each of the $T$ decision points, the controller constructs a candidate set
$\mathcal{A}_t=\{a_t^{(0)},\ldots,a_t^{(K-1)}\}$.
The \emph{anchor} $a_t^{(0)}$ is the default decode that the original policy would execute, while the \emph{challengers} $a_t^{(1)},\ldots,a_t^{(K-1)}$ are sampled using independent diffusion or flow noise. The selected chunk is then executed open-loop until the next decision point.

The objective is to select an action chunk at each decision point to maximize task success under a strict deployment contract: the controller cannot reset, fork, or probe the environment; access privileged state; or observe the environment-level success signal, which is available only to the evaluation harness. Candidate selection therefore requires answering two distinct questions: \emph{what control response is appropriate for this candidate at the current task stage}, and, among candidates deemed executable, \emph{which one should be preferred}? Conventional scalar critics address only the latter through ranking, whereas \PassCritic{} explicitly models the former through phase-semantic verification.

\subsection{\PassCritic{}: Phase-Semantic Verification}
\label{sec:critic}

\paragraph{Progress frontier.} We represent the stage structure of each task as a small Directed Acyclic Graph (DAG) $G=(\mathcal V,\mathcal E)$, where each node in $\mathcal V$ denotes a task stage paired with a visually checkable completion predicate, and each edge in $\mathcal E$ indicates a prerequisite relation, as shown in the top of Figure~\ref{fig:framework}. The DAG is generated once per task by an LLM from the natural-language task specification provided by the benchmark and validated against reference graphs before evaluation. At each decision point, a trained progress estimator $\Phi$ infers the completed-stage set $\mathcal S_t=\Phi(o_t)$ from the current RGB observation $o_t$. Each stage is scored by a lightweight MLP using CLIP embeddings~\citep{radford2021clip} of the current view, its difference from a reference view, and the corresponding stage description. Given $\mathcal S_t$, traversing the DAG then yields the \emph{frontier} $z_t$, defined as the set of incomplete stages whose prerequisites have already been satisfied:
\begin{equation}
z_t=\{\,v\in\mathcal V \mid v\notin\mathcal S_t,\ \mathrm{pa}(v)\subseteq\mathcal S_t\,\},
\label{eq:frontier}
\end{equation}
where $\mathrm{pa}(v)\subseteq\mathcal V$ denotes the parents of stage $v$ in the DAG. A stage therefore enters $z_t$ once all of its prerequisites are satisfied while the stage itself is not yet completed. The frontier grounds every later judgment in the task's current phase. Finally, $z_t$ is rendered into a compact progress-conditioned prompt, and under this prompt $\pi$ decodes the anchor and the challengers.

\begin{figure}[t]
\centering
\includegraphics[width=1\columnwidth]{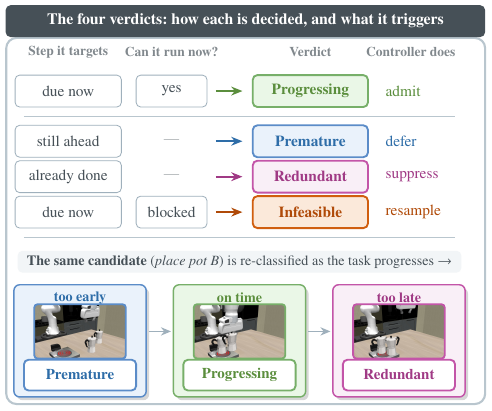}
\caption{Verdict composition and control routing. \emph{Top:} The phase head locates a candidate's target relative to the current frontier $z_t$ as \emph{past}, \emph{frontier}, or \emph{future}, while the feasibility head separates frontier candidates into \emph{Progressing} and \emph{Infeasible}. Only \emph{Progressing} candidates proceed to ranking and calibrated acceptance. \emph{Bottom:} As the robot advances through the task, the same action chunk transitions from \emph{Premature} to \emph{Progressing} and finally to \emph{Redundant}, illustrating that its verdict is determined by the current task phase.}
\label{fig:verdictmap}
\end{figure}

\paragraph{Four-way verdicts.} The quality of a candidate is not intrinsic, since its suitability depends on both the current task phase and whether its intended transition is feasible. For each candidate $a^{(k)}$, a phase head predicts the position $\widehat\rho_k$ of its targeted stage relative to the current frontier $z_t$, as $\widehat\rho_k\in\{\textit{past},\textit{frontier},\textit{future}\}$. A feasibility head predicts whether the intended transition can be executed from the current state as $\widehat f_k\in\{0,1\}$. As shown in Figure~\ref{fig:verdictmap}, these two predictions are combined to produce the phase-semantic verdict $v_t^{(k)}$ of candidate $k$ at decision point $t$, as:
\begin{equation}
v_t^{(k)}=\begin{cases}
\emph{Redundant}, & \widehat\rho_k=\textit{past},\\
\emph{Premature}, & \widehat\rho_k=\textit{future},\\
\emph{Infeasible}, & \widehat\rho_k=\textit{frontier},\ \widehat f_k=0,\\
\emph{Progressing}, & \widehat\rho_k=\textit{frontier},\ \widehat f_k=1.
\end{cases}
\label{eq:verdict}
\end{equation}

As the frontier advances, the same chunk can drift from \emph{Premature} to \emph{Progressing} to \emph{Redundant} without changing a single coordinate, as shown in the bottom panel of Figure~\ref{fig:verdictmap}, illustrating that its verdict is determined by the current task phase.
Two auxiliary heads supply a rank score $s_k$ and a recovery risk $\widehat r_k$, and both are consulted only inside the admitted set.

\paragraph{Candidate representation.} Each candidate is embedded into a \FeatDim{}-dimensional vector $x_k$ that couples action-chunk statistics with the state the action would act in. As shown in the middle of Figure~\ref{fig:framework}, this vector concatenates five blocks: the current DAG state (40), which carries the frontier and the per-stage satisfaction predicates; the task instruction (64); a candidate-conditioned image summary (128); the action chunk together with its context in the candidate set (160); and a retrieval-alignment block supplied by \DualMem{} (24), which is zeroed when memory is off. A query formed from the candidate and the current frontier pools the image block, so two candidates at the same observation can receive different visual features. Every feature is computable before the chunk is executed. \PassCritic{} itself is a lightweight shared-trunk multi-head network that maps this representation to the four predictions:
\begin{equation}
\big(\widehat\rho_k,\widehat f_k,s_k,\widehat r_k\big)=\mathrm{PassCritic}(x_k),
\label{eq:critic}
\end{equation}
where $\mathrm{PassCritic}=(g_\rho,g_f,g_s,g_r)\circ h$ consists of a shared MLP trunk $h$ followed by the phase head $g_\rho$, the feasibility head $g_f$, the rank head $g_s$, and the risk head $g_r$. This network is trained once on training tasks disjoint from evaluation and kept frozen thereafter (\extapp{app:verifier}{D}).

\paragraph{Decision rule.} Let the \emph{admitted set} $\mathcal F_t$ contain the challengers judged \emph{Progressing} with confidence at least $p_{\min}$ and risk at most $r_{\max}$, yielding a reject option related to selective prediction~\citep{geifman2019selectivenet}. If $\mathcal F_t$ is non-empty, the rank-best challenger $k^*=\arg\max_{k\in\mathcal F_t}s_k$ replaces the anchor only when its margin clears a threshold $\widehat\tau$ calibrated offline, so that overrides carry a finite-sample risk bound (\extapp{app:proofs}{B}), a goal closely related to risk-controlling prediction~\citep{bates2021rcps}. If $\mathcal F_t$ is empty, a bounded recovery is selected by the dominant failure verdict $\widehat v_t$, the verdict with the largest posterior mass aggregated over the candidate set. That verdict routes the response, where \emph{Premature} defers and re-establishes the prerequisite, \emph{Redundant} refreshes the frontier and suppresses the stale action, and \emph{Infeasible} re-solicits candidates. Each recovery round appends a verdict-specific instruction to the progress-conditioned prompt and redraws challengers, for at most $B$ rounds before falling back to the saved anchor. Formally, the executed chunk $a_t^{\rm exec}$ is given by:
\begin{equation}
a_t^{\rm exec}=\begin{cases}
a^{(k^*)}, & \mathcal F_t\ne\emptyset \text{ and } s_{k^*}-s_0>\widehat\tau,\\
\operatorname{Recover}(\widehat v_t), & \mathcal F_t=\emptyset \text{ and } b_t<B,\\
a^{(0)}, & \text{otherwise},
\end{cases}
\label{eq:decision}
\end{equation}
where $s_0$ denotes the anchor's rank score, $b_t$ the number of recovery rounds already used, and $B{=}2$ the retry budget in all experiments.

\begin{table*}[!t]
\centering
\small
\setlength{\tabcolsep}{4.5pt}
\begin{tabular*}{\textwidth}{@{\extracolsep{\fill}}llccccc@{}}
\toprule
\multirow{2}{*}{Method} & \multirow{2}{*}{Test-time judgment} & RoboTwin~2.0 & LIBERO-10 & CALVIN ABC$\rightarrow$D & \multicolumn{2}{c}{ManiSkill3} \\
\cmidrule(lr){6-7}
 & & SR (\%) & SR (\%) & Avg.\ len (Len-5) & SFT & RL-FT \\
\midrule
\ctx{Best-of-$K$ oracle (privileged)} & \ctx{simulator replay} & \ctx{\RTConfirmOracle{}} & \ctx{\LTenOracle{}} & \ctx{\CalvinOracleFifty{}} & \ctx{---} & \ctx{---} \\
\midrule
\PolicyName{} greedy decode & none ($K{=}1$) & \RTConfirmBase{} & \LTenBase{} & \CalvinBaseChain{} (\CalvinLenFive{}) & \MSSftBase{} & \MSRlBase{} \\
Random-of-$K$ & none & \RTRandomK{} & \LTenRandomK{} & \CalvinRandomK{} (\CalvinRandomKLenFive{}) & --- & \MSRlRandom{} \\
\midrule
V-GPS softmax~\citep{nakamoto2024vgps} & scalar $Q$ & \CmpRTVGPSSoftmax{} & \LTenVGPSSoftmax{} & \CmpCalvinVGPSSoftmax{} & \MSSftVGPSSoftmax{} & \MSRlVGPSSoftmax{} \\
V-GPS $+$ anchor~\citep{nakamoto2024vgps} & scalar $Q$, gated & \CmpRTVGPSAnchor{} & \LTenVGPSAnchor{} & \CmpCalvinVGPSAnchor{} & \MSSftVGPSAnchor{} & \MSRlVGPSAnchor{} \\
VLA-ATTC (RAC)~\citep{li2026vlaattc} & pairwise, gated & \CmpRTRAC{} & \LTenRAC{} & \CmpCalvinRAC{} & \MSSftRAC{} & \best{\MSRlRAC{}} \\
RoboMonkey verifier~\citep{kwok2025robomonkey} & VLM score & \RTRoboMonkey{} & \LTenRoboMonkey{} & --- & --- & --- \\
SafeBimanual~\citep{deng2025safebimanual} & safety-cost guidance & \RTSafeBimanual{} & --- & --- & --- & --- \\
\midrule
\PassCritic{} (critic-only ablation) & four-way verdict & \RTGateRecovery{} & \LTenCritic{} & \CalvinCritic{} (\CalvinCriticLenFive{}) & \MSSftMethod{} & \MSRlMethod{} \\
\midrule
\PassCritic{} $+$ \DualMem{} (full) & verdict $+$ experience reuse & \best{\RTMemoryFull{}$^\dagger$} & \best{\LTenDualMem{}} & \best{\CalvinDualMem{} (\CalvinDualMemLenFive{})} & \best{\MSSftDualMem{}} & \best{\MSRlDualMem{}} \\
\bottomrule
\end{tabular*}
\caption{Main results. Methods use $K{=}\KCand$ and share the same \PolicyName{} checkpoint and official checkers within each declared protocol; \textbf{bold} marks the best deployable result and \ctx{dark gray} the privileged oracle reference. $\dagger$~RoboTwin full-method result: 1{,}000 sequential within-task episodes, matched against \RTMemoryOff{}\% memory-off (Table~\ref{tab:memory}); the \RTGateRecovery{}\% critic-only result uses a separate 200-episode paired protocol and is not its baseline. In the other columns, memory-on and memory-off rows share the stated benchmark budget and episode order.}
\label{tab:main}
\end{table*}

\subsection{\DualMem{}: Phase-Aligned Experience Reuse}
\label{sec:memory}

\PassCritic{} produces a judgment at every decision, and \DualMem{} makes these judgments cumulative through an online store and an offline store.

\paragraph{Online episodic buffer.} Within an episode, one record per decision stores five fields: the frontier stage, the candidate family, which is the noise-seed group the executed candidate was drawn from, a compact action summary, the critic's verdict with its posteriors, and a \emph{self-assessed outcome}, namely the progress-frontier delta observed after execution, judged by the critic and the stage predicates rather than by any environment signal.

\paragraph{Offline experiential store.} At episode end the buffer is consolidated into a per-task store: records are deduplicated by stage and family, weighted by outcome, and kept in a bounded active window. Every task starts cold, so memory can only help within its own deployment run.

\paragraph{Phase-aligned retrieval.} In later episodes of the same task, the store is queried with the current frontier stage. Let $\mathcal M(z_t)$ denote the stored records whose stage matches $z_t$. Retrieval selects the most similar past decisions,
\begin{equation}
\mathcal R_t=\operatorname*{top}_{m\in\mathcal M(z_t)}\ \mathrm{sim}\big(\phi(a),\phi(a_m)\big),
\label{eq:retrieval}
\end{equation}
where $a$ denotes the candidate under evaluation, $a_m$ the action stored in record $m$, $\phi$ the compact action summary, and $\mathrm{sim}$ cosine similarity, while $\mathcal R_t$ collects the highest-scoring matches. The retrieved records act through exactly two pathways. (i)~\emph{Retrieval-alignment features} enter the critic input and shift its phase-conditioned prior toward decisions that historically advanced this stage. (ii)~\emph{Generation bias} reweights candidate seed families and triggers recovery earlier at stages with recorded failures. Retrieval stays sparse at deployment, and both pathways leave the policy prompt and the policy weights untouched. In the memory-off setting, the retrieval-alignment block is zero and the candidate-family weights stay uniform.

Together, the online and offline stores close the loop of verification, execution, and experience reuse. Since memory retains the critic's structured judgments, it directly addresses two major limitations of a memoryless controller: phase misclassification and ineffective candidate generation, as analyzed in Table~\ref{tab:memory}. \extapp{app:proofs}{B} further characterizes the performance bound: under the same policy prompt and seed-family choices, within-run memory cannot outperform an oracle with access to the corresponding optimal decisions.

\section{Experiments}
\label{sec:experiments}

In this section, we evaluate two questions. First, does preserving candidate phase semantics improve test-time selection beyond scalar ranking and anchor-based gating? Second, does reusing these judgments through \DualMem{} further improve a strong controller during sequential deployment? The VLA policy remains frozen throughout.

\subsection{Settings}
\label{sec:setup}

\paragraph{Benchmarks.}
We evaluate four complementary manipulation settings. \textbf{RoboTwin~2.0}~\citep{robotwin2} uses 10 representative bimanual tasks (Rep10), official \ChunkSteps{}-step chunks, and official checkers. Selector comparisons use \RTConfirmN{} paired episodes per method; the separate memory study uses \RTMemoryN{} sequential episodes, 100 per task. \textbf{LIBERO-10}~\citep{liu2023libero} uses 10 tasks with 20 episodes each. \textbf{CALVIN} ABC$\rightarrow$D~\citep{mees2022calvin} uses \CalvinChains{} fixed scene-D chains and reports average chain length and Len-$k$ success. \textbf{ManiSkill3}~\citep{tao2024maniskill3} evaluates PutOnPlateInScene25Main with an SFT base over 200 episodes and an RL-finetuned base~\citep{rlinf2025} over 200. Full protocols appear in \extapp{app:protocols}{F}.

The paired selector study and sequential memory study use disjoint episode sets: the former compares decision rules, whereas the latter measures gains from accumulated deployment experience. Statistical comparisons remain within each protocol.

\paragraph{Base policy and candidates.}
Within each benchmark, all selectors use the same frozen \PolicyName{} checkpoint and $K{=}\KCand$ candidates: one anchor and $K{-}1$ challengers. Greedy decoding is the $K{=}1$ reference, and RoboTwin episodes average \RTDecisionsPerEp{} decisions. Task DAGs are fixed before evaluation and achieve \DAGLLMStageAgree{}\% agreement with reference graphs. On \FrontierEvalN{} held-out examples, the frozen progress estimator achieves \FrontierStageAcc{}\% stage accuracy and \FrontierExactMatch{}\% frontier exact match.

\paragraph{Implementation.} 
The critic is a $3{\times}256$ GELU MLP with four heads. Admission and acceptance thresholds are calibrated on held-out episodes and then fixed. Disabling memory zeros the retrieval features and restores uniform candidate-family weights. Verification requires one critic forward pass per candidate, while policy decoding remains the dominant cost.

\paragraph{Baselines.}
We compare greedy decoding, Random-of-$K$, locally reproduced V-GPS~\citep{nakamoto2024vgps} with and without an anchor gate, and round-robin VLA-ATTC~\citep{li2026vlaattc}. RoboMonkey~\citep{kwok2025robomonkey} and SafeBimanual~\citep{deng2025safebimanual} are included where applicable. Reproduced selectors share candidates, seeds, checkers, and budgets. Simulator-replay best-of-$K$ is reported only as a privileged oracle.

\paragraph{Statistics.} 
Comparisons are paired by episode or instruction chain. We report paired bootstrap intervals for success-rate differences, exact McNemar tests for paired success outcomes, sign-flip tests for CALVIN chain length, and Wilcoxon signed-rank tests for task-level comparisons. The selector and memory protocols are analyzed independently.

\subsection{Main Results}
\label{sec:results-main}

\paragraph{Scalar selection can hurt a strong default.}
Table~\ref{tab:main} shows that on RoboTwin~2.0, Random-of-$K$ and V-GPS softmax obtain \RTRandomK{}\% and \CmpRTVGPSSoftmax{}\%, below greedy decoding at \RTConfirmBase{}\%. Many alternatives target completed or future stages or cannot realize the current transition, so ranking without phase semantics may replace a valid anchor with an inappropriate action. Anchor retention mitigates this failure: V-GPS $+$ anchor and RAC reach \CmpRTVGPSAnchor{}\% and \CmpRTRAC{}\%, respectively, but still collapse distinct control responses into a common preference signal.

\begin{figure}[t]
\centering
\includegraphics[width=0.80\columnwidth]{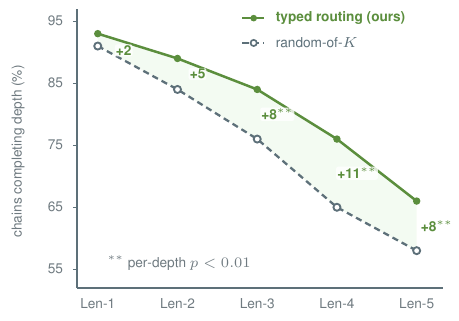}
\caption{Gains from phase-semantic control increase with task depth over \CalvinChains{} paired CALVIN chains. The improvement grows from $+$2\,pp at Len-1 to $+$11\,pp at Len-4 and is significant at Len-3, Len-4, and Len-5 ($p{<}0.01$).}
\label{fig:calvindepth}
\end{figure}

\PassCritic{} reaches \RTGateRecovery{}\%, outperforming the strongest scalar reproduction by 6.0 points and greedy decoding by \RTCriticGain{} points. Under the same calibrated acceptance mechanism, four-way output exceeds scalar output by 7.0 points and yields a positive interaction ($\Delta_{\rm int}{=}\RTFactorInteraction{}$\,pp, 95\%~CI \RTFactorInteractionCI{}, $p{=}\RTFactorInteractionP{}$). The same interaction is observed on ManiSkill3-SFT (\MSSFFactorialInteraction{}\,pp). These results show that the gain comes from phase-semantic admission rather than gating alone.
\paragraph{Results across benchmarks and base policies.} 
On LIBERO-10, \PassCritic{} raises success from \LTenBase{}\% to \LTenCritic{}\% (\LTenGain{} points, $p{<}0.05$), approaching the \LTenOracle{}\% oracle. On CALVIN, Random-of-$K$ already increases average chain length from \CalvinBaseChain{} to \CalvinRandomK{}, indicating that sampled alternatives are often useful. \PassCritic{} further reaches \CalvinCritic{}, improving over Random-of-$K$ by \CalvinConfirmDelta{} ($p{=}\CalvinConfirmP$), with larger gains at deeper chain positions (Figure~\ref{fig:calvindepth}). On ManiSkill3, it raises the SFT base from \MSSftBase{}\% to \MSSftMethod{}\% and the RL-finetuned base from \MSRlBase{}\% to \MSRlMethod{}\%, showing compatibility with both post-training procedures.

\paragraph{Memory pathways and controls.} 
The sequential RoboTwin study compares \DualMem{} with a matched memory-off controller that already includes semantic admission, calibrated acceptance, and bounded recovery, thereby isolating the effect of memory within the same protocol. \DualMem{} improves success from \RTMemoryOff{}\% to \best{\RTMemoryFull{}\%} (95\%~CI \RTMemoryCI{}\,pp; exact McNemar $p{=}\RTMemoryMcNemarP{}$) and yields gains on 8 of 10 tasks (task-level Wilcoxon $p{=}\RTMemoryWilcoxonP{}$). Retrieval alignment and generation bias individually improve success by 1.3 and 0.8 points, and their combination yields the full \RTMemoryDelta{}-point gain without updating the policy or critic weights.

\subsection{Ablation Study}
\label{sec:results-semantics}

We next isolate the information carried by the verdict, its deployment usage, and the contribution of stored experience.

\begin{table}[t]
\centering
\small
\setlength{\tabcolsep}{6pt}
\begin{tabular*}{\columnwidth}{@{\extracolsep{\fill}}lcc@{}}
\toprule
Controller readout & SR (\%) & p-value \\
\midrule
Scalar quality score & \RTScalarGated{} & \RTTypedGatedP{} \\
Binary phase (now / not-now) & \RTBinaryPhase{} & \RTFourVsBinaryP{} \\
Four-way w/o phase relation & \RTPhaseOff{} & \RTFourVsPhaseOffP{} \\
Four-way w/o feasibility & \RTFeasOff{} & \RTFourVsFeasOffP{} \\
Four-way verdict (ours) & \best{\RTTypedGated{}} & --- \\
\midrule
$+$ recovery, blind resampling & \RTBlindRecovery{} & --- \\
$+$ recovery, verdict-routed & \RTRoutedRecovery{} & \RTRoutedVsBlindRecoveryP{}$^\dagger$ \\
\bottomrule
\end{tabular*}
\caption{Semantic readout ablation on RoboTwin~2.0 over \RTConfirmN{} paired episodes. All rows share candidates, seeds, acceptance architecture, calibration split, and target risk $\alpha{=}\CalibAlpha{}$, and only the critic readout changes; the margin threshold is calibrated separately for each readout. P-values are paired exact tests against the four-way verdict row; $\dagger$ compares verdict-routed with blind resampling.}
\label{tab:semantics}
\end{table}

Table~\ref{tab:semantics} varies only the critic readout while fixing the representation and calibrated acceptance. Scalar and binary readouts reach \RTScalarGated{}\% and \RTBinaryPhase{}\%, respectively, compared with \RTTypedGated{}\% for the four-way verdict. Removing phase reduces success to \RTPhaseOff{}\%, whereas removing feasibility yields \RTFeasOff{}\%. The larger drop without phase is consistent with the prevalence of \emph{Premature} and \emph{Redundant} candidates in Table~\ref{tab:verdicts}. Thus, the main gain comes from preserving each candidate's relation to the current phase rather than from gating alone.

Verdict-routed recovery improves success by 1.5 points over blind resampling, but the difference is not significant at the present sample size
($p{=}\RTRoutedVsBlindRecoveryP{}$).
This smaller effect is consistent with the design: recovery is invoked only when semantic admission finds no eligible candidate, whereas admission operates at every decision point. We therefore treat verdict routing as a control consequence of semantic judgment; the principal measured gain comes from semantic admission.

\begin{table}[t]
\centering
\small
\setlength{\tabcolsep}{5pt}
\begin{tabular*}{\columnwidth}{@{\extracolsep{\fill}}lccc@{}}
\toprule
Verdict & Candidates & Executed & Prod.\,/\,unprod. \\
\midrule
\emph{Progressing} & \RTVerdCandProg{} & \RTVerdExecProg{} & \RTVerdProdProg{}\,/\,\RTVerdUnprodProg{} \\
\emph{Premature} & \RTVerdCandPrem{} & \RTVerdExecPrem{} & \RTVerdProdPrem{}\,/\,\RTVerdUnprodPrem{} \\
\emph{Redundant} & \RTVerdCandRed{} & \RTVerdExecRed{} & \RTVerdProdRed{}\,/\,\RTVerdUnprodRed{} \\
\emph{Infeasible} & \RTVerdCandInf{} & \RTVerdExecInf{} & \RTVerdProdInf{}\,/\,\RTVerdUnprodInf{} \\
\bottomrule
\end{tabular*}
\caption{Verdict usage on RoboTwin~2.0, logged on a task subset of the paired protocol (\PassCritic{} arm of Table~\ref{tab:main}; 412 executed decisions, 3{,}458 candidates). Outcomes are self-assessed after execution (productive = positive frontier delta). Candidate counts include recovery rounds and exclude low-confidence abstentions.}
\label{tab:verdicts}
\end{table}

Table~\ref{tab:verdicts} shows that only \RTVerdCandProg{} of 3{,}458 candidates are \emph{Progressing}; most alternatives should instead be delayed, suppressed, or resampled. This explains why ranking without semantic type can underperform the anchor. \emph{Premature} and \emph{Redundant} comprise 68\% of verdicts, versus 12\% \emph{Infeasible}, consistent with the larger loss when phase information is removed. Executed \emph{Progressing} chunks advance the frontier in 37\% of cases, compared with 12\% for the other verdicts.

\begin{figure*}[!t]
\centering
\includegraphics[width=\textwidth]{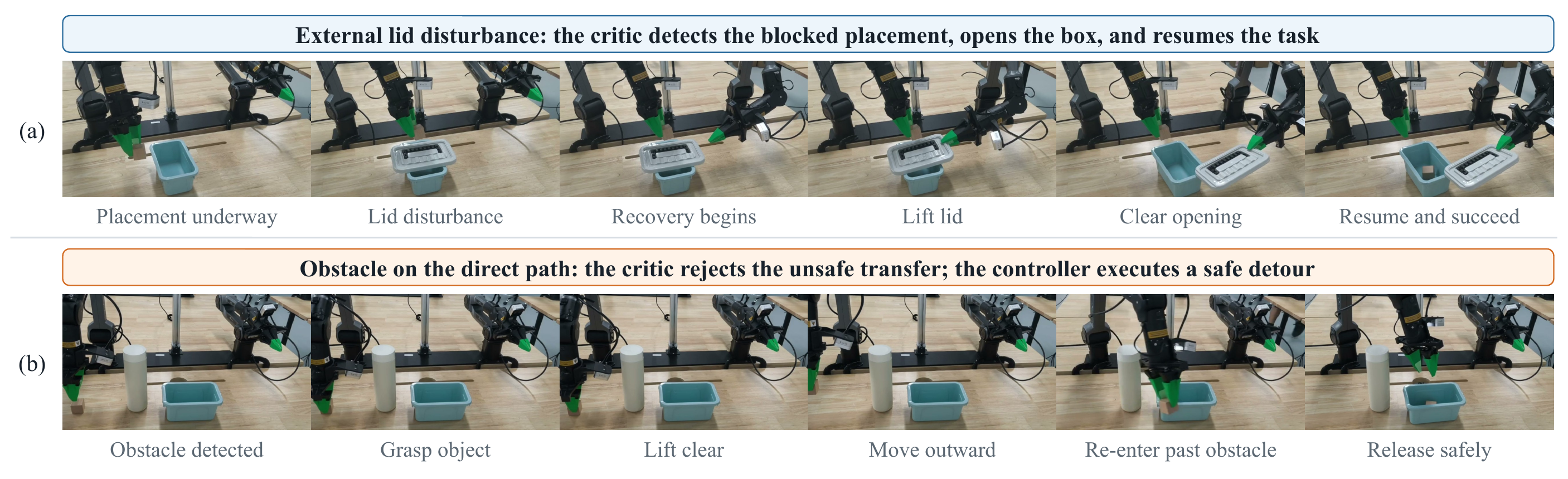}
\caption{Qualitative dual-arm recovery. \textbf{(a)} A lid disturbance makes placement \emph{Infeasible}, so the controller opens the lid. \textbf{(b)} An obstacle blocks direct transfer, so the controller takes a feasible detour.}
\label{fig:realrobot}
\end{figure*}

\paragraph{Memory pathways and controls.}
\label{sec:results-memory}

\begin{table}[t]
\centering
\small
\setlength{\tabcolsep}{6pt}
\begin{tabular*}{\columnwidth}{@{\extracolsep{\fill}}lc@{}}
\toprule
Configuration & SR (\%) \\
\midrule
Memory off & \RTMemoryOff{} \\
Shuffled judgments (control) & \RTMemoryShuffled{} \\
Retrieval-alignment pathway only & \RTMemoryRetrievalOnly{} \\
Generation-bias pathway only & \RTMemoryGenerationOnly{} \\
\DualMem{} (both pathways) & \best{\RTMemoryFull{}}~(\RTMemoryDelta{}) \\
\midrule
\ctx{Best-of-$K$ oracle (privileged, paired protocol)} & \ctx{\RTConfirmOracle{}} \\
\bottomrule
\end{tabular*}
\caption{\DualMem{} ablation on RoboTwin Rep10 over \RTMemoryN{} sequential episodes, with task-boundary resets and matched budgets and seeds. Gray denotes the oracle from the separate paired protocol.}
\label{tab:memory}
\end{table}

Table~\ref{tab:memory} tests whether memory gains depend on correctly aligned records. Shuffling phase--verdict--outcome associations reduces success from \RTMemoryFull{}\% to \RTMemoryShuffled{}\% (exact McNemar $p{=}\RTMemoryShuffledP{}$). Retrieval alignment and generation bias alone reach \RTMemoryRetrievalOnly{}\% and \RTMemoryGenerationOnly{}\%, while their combination reaches \RTMemoryFull{}\%, showing complementary effects on candidate evaluation and generation. The stored self-assessment also separates success-reaching from non-success-reaching decisions by $\Delta{=}\MemDelta{}$ ($\mu_1{=}\MemMuOne{}$ vs.\ $\mu_0{=}\MemMuZero{}$, CI \MemDeltaCI{}), supporting reward-free weighting and retrieval.

\subsection{Analysis and Limitations}
\label{sec:boundaries}

\paragraph{Headroom analysis.}
On RoboTwin, greedy and privileged best-of-$K$ achieve \RTConfirmBase{}\% and \RTConfirmOracle{}\%, leaving \RTSelectionHeadroom{} points of selection headroom, of which \PassCritic{} recovers \RTCriticGain{}. Performance saturates as $K$ increases, while a local margin-threshold sweep changes success by at most 4.5 points. The remaining gap therefore reflects both missing successful proposals and critic or acceptance errors.

\paragraph{Override regression.}
The calibrated acceptance rule limits harmful replacement of correct anchors (Proposition~1, \extapp{app:proofs}{B}). Observed regression rates are \RTRegressRate{}\% on RoboTwin, \LTenRegressRate{}\% on LIBERO-10, and \CalvinRegressRate{}\% on CALVIN. These low regression rates indicate that the acceptance test suppresses harmful overrides while still allowing beneficial replacements.

\paragraph{Real-robot deployment.}
Figure~\ref{fig:realrobot} shows two qualitative dual-arm recoveries: opening a disturbed lid before placement and detouring around an obstructed transfer path. These cases illustrate verdict-specific responses and are consistent with the recovery behavior observed in simulation. The current hardware evidence remains qualitative, with additional controls in the supplementary material.

\paragraph{Limitations.}
The controller can execute only proposals produced by the frozen policy and cannot recover when none is successful; the oracle gap and CALVIN prompt-mixing study in \extapp{app:negative}{O} characterize this ceiling. Frontier estimation is imperfect
(\FrontierExactMatch{}\% exact match), quantitative evaluation remains simulated, and hardware evidence is qualitative. \DualMem{} currently reuses experience only across repeated deployments of the same task, leaving cross-task transfer for future work.

\section{Conclusion}

In this work, we propose \PassCritic{}, a phase-semantic critic that assigns
each candidate one of four verdicts for action selection and recovery, which
improves $\pi_{0.5}$ by up to \RTCriticGain{} percentage points over greedy
decoding. Furthermore, we introduce \DualMem{} to reuse phase-aligned decisions
across episodes for later candidate evaluation and generation. Experiments on
RoboTwin~2.0, LIBERO-10, CALVIN, and ManiSkill3 show consistent gains,
including an improvement from \RTMemoryOff{}\% to \RTMemoryFull{}\% under
sequential deployment.

\section*{Acknowledgments}
This work was supported in part by the National Natural Science Foundation of
China under Grant 62676018, and the Fundamental Research Funds for the Central
Universities under JKF-2026064993185.

\bibliography{references}

\clearpage
\appendix
\setcounter{secnumdepth}{2}
\setcounter{section}{0}
\setcounter{table}{0}
\setcounter{figure}{0}
\renewcommand{\thetable}{S\arabic{table}}
\renewcommand{\thefigure}{S\arabic{figure}}
\renewcommand{\thealgorithm}{S\arabic{algorithm}}
\twocolumn[{\centering\LARGE\bfseries Technical Appendix\par\vspace{1.5em}}]
\suppressfloats[t]
\renewcommand{\thesection}{\Alph{section}}

This appendix connects the main paper's claims to their formal conditions,
implementation details, evaluation protocols, additional diagnostics, and
boundary results.

\section{System Overview}
\label{app:system}

\PassCritic{} assigns a phase-semantic verdict to each candidate before
execution. The controller runs in the following order:
\begin{enumerate}\setlength\itemsep{1pt}
\item Estimate the current task stage from the RGB observation.
\item Form the default anchor and $K{-}1$ independently seeded challengers.
\item Predict phase and feasibility, assign a verdict, and rank the
      \emph{Progressing} candidates.
\item Execute the best admitted challenger when its margin clears the
      threshold; otherwise execute the anchor.
\item If no candidate is admitted, run at most two verdict-guided recovery
      rounds, then execute the saved anchor.
\item After execution, self-assess the frontier change and write the decision
      to online memory; consolidate it into the per-task offline store at
      episode end so later decisions can retrieve same-stage experience.
\end{enumerate}
The loop therefore closes both within a decision, through verdict-routed
control, and across episodes, through write--consolidate--retrieve reuse. It
uses the current observation, policy candidates, critic outputs, and stored
self-assessments.

\begin{table}[!ht]
\centering
\small
\setlength{\tabcolsep}{3pt}
\begin{tabularx}{\columnwidth}{@{}>{\raggedright\arraybackslash\hsize=0.651\hsize}X>{\raggedright\arraybackslash\hsize=1.349\hsize}X@{}}
\toprule
Role & Evidence \\
\midrule
Mechanism & RoboTwin $2\!\times\!2$: four-way verdicts gain value under anchor-gated control. \\
Replication & ManiSkill3-SFT repeats the factorial with a different base and reproduces the positive interaction pattern. \\
Operating range & Paired evaluations cover selection headroom, near-ceiling, long-horizon, and base-policy regimes. \\
Extensions & Recovery routes empty-admission events; \DualMem{} reuses stored verdicts across sequential episodes. \\
\bottomrule
\end{tabularx}
\caption{Summary of the evidence reported for each system component.}
\label{tab:claim-hierarchy}
\end{table}

Appendix~\ref{app:proofs} analyzes calibrated override, candidate support,
memory, and recovery. The empirical studies test the corresponding
predictions.

\section{Theory and Analysis}
\label{app:proofs}

Table~\ref{tab:theorymap} lists each formal result, its status, and its
empirical check. Proposition~1 gives a finite-sample bound for calibrated
override on distribution $Q$. Lemma~1 and Propositions~2--3 characterize
the roles of selection, candidate support, and memory. Section~\ref{app:descriptive}
gives three additional analyses used in the experiments.

\subsection{Notation}
\label{app:notation}

\begin{table}[!ht]
\centering
\small
\setlength{\tabcolsep}{2pt}
\begin{tabularx}{\columnwidth}{@{}l>{\raggedright\arraybackslash\hsize=1.175\hsize}X>{\raggedright\arraybackslash\hsize=0.800\hsize}X>{\raggedright\arraybackslash\hsize=1.025\hsize}X@{}}
\toprule
Result & Statement & Conditions & Evaluation \\
\midrule
L1 & tree-oracle identity; headroom decomposition & identity (A0--A2) & A3 anchor control \\
P1 & override-risk control, memory off & certified on $Q$ & regression vs.\ $\alpha$ \\
P2 & sampling ceiling; diminishing returns in $K$ & bound & support diagnostics; $K$-sweep \\
P3 & within-run memory $\le$ reachable-family oracle & bound & prompt/family test \\
--- & critical-decision error decomposition & descriptive & prediction vs.\ realization \\
--- & self-judgment informativeness transition & C2 & $\Delta$ estimate; shuffle control \\
--- & recovery trigger enrichment & hypothesis, untested & override-only vs.\ recovery arms \\
\bottomrule
\end{tabularx}
\caption{Formal results, conditions, and empirical evaluations.}
\label{tab:theorymap}
\end{table}

Table~\ref{tab:notation} collects the symbols used in the main paper
and in this appendix.

\begin{table}[!ht]
\centering
\small
\setlength{\tabcolsep}{2.5pt}
\begin{tabularx}{\columnwidth}{@{}l>{\raggedright\arraybackslash\hsize=1.000\hsize}X@{}}
\toprule
Symbol & Meaning \\
\midrule
$\pi$ & base VLA policy used at evaluation \\
$o_t,\,p_t$ & observation and text prompt at decision $t$ \\
$\mathcal{A}_t$ & one default anchor plus $M=K{-}1$ stochastic challengers \\
$a^{(0)}$ & anchor: the policy's default decode (executed absent our system) \\
$K,\ M$ & total candidates; stochastic challengers $M=K{-}1$ ($K{=}\KCand{}$ unless noted) \\
$H$ & action-chunk length (\ChunkSteps{} steps on RoboTwin~2.0) \\
$\sigma$ & selector: maps deployable information to an index in $\mathcal{A}_t$ \\
$\sigma_{\mathrm{g}}$ & greedy selector (always the anchor) \\
$\sigma^{\star}$ & theoretical self-consistent tree-oracle selector \\
$\psi^{c}_t(a)$ & continuation-indexed twist: $\Pr[\text{success}\mid\text{execute }a\text{ at }t,\text{ then follow }c]$ \\
$\psi^{\star}_t(a)$ & specialization to the self-consistent tree-oracle continuation $c^{\star}$ \\
$\hat\psi$ & learned structured twist (the deployed critic's semantic outputs and conditional rank) \\
$\mathcal{P},\mathcal{F},\mathcal{U}$ & reachable prompt variants, seed families, and $\mathcal{U}=\mathcal{P}\times\mathcal{F}$ \\
$S_{\mathcal{U}}$ & tree-oracle event over adaptive choices in the reachable prompt--family space \\
$L,\ m_{\rm L},\ m_{\rm U}$ & actual critical-decision count and its valid lower/upper bounds \\
$\varepsilon_{\rm total},\ q_{\mathrm{hi}}$ & per-critical-decision end-to-end pipeline error (verdict + admission + ranking); per-decision selection cap \\
$Y(\sigma),\,\mathrm{SR}(\sigma)$ & episode success indicator and its mean $\mathbb{E}[Y(\sigma)]$ \\
$S$ & tree-oracle event: some selection path over the sampled sets succeeds \\
$G$ & greedy-success event $\{Y(\sigma_{\mathrm{g}})=1\}$ \\
$s_{\rm dec},\,s_{\rm ep},\,h,\,r$ & decision support $\Pr[S_t]$, episode-tree support $\Pr[S]$, headroom, realization \\
$\mu_1,\mu_0,\Delta$ & positive-endorsement rates for $y{=}1/0$ and semantic informativeness gap $\Delta=\mu_1-\mu_0$ \\
$\tau,\,p_{\min},\,r_{\max}$ & \CalAcc{} thresholds: score margin, progress floor, recovery-risk ceiling \\
$H_e$ & harm score of episode $e$ (Prop.~1) \\
$n,\,\alpha,\,\beta$ & calibration size, regression budget, helpful-flip probability \\
$d$ & critic feature dimension ($d=\FeatDim$) \\
$\mathcal{D}$ & offline counterfactual training pool (\PoolRecords{} records) \\
$\mathcal{M}$ & experiential memory store \\
\bottomrule
\end{tabularx}
\caption{Notation.}
\label{tab:notation}
\end{table}

\subsection{Setup: Selection as Twisted Inference}

Episodes are drawn i.i.d.\ from a benchmark distribution. At each
decision $t$ the base policy proposes
$\mathcal{A}_t=\{a^{(0)},\dots,a^{(K-1)}\}$ with anchor $a^{(0)}$ (the
policy's default decode, i.e.\ what deployment executes absent our
system; candidates $1,\dots,K{-}1$ are stochastic draws around it). A
\emph{selector} $\sigma$ maps
deployment-observable information to an index into $\mathcal{A}_t$;
$\sigma_{\mathrm{g}}$ always returns the anchor. All selectors are
coupled on the same candidate draws (same seeds), so differences are
attributable to selection alone. $Y(\sigma)\in\{0,1\}$ denotes episode
success and $\mathrm{SR}(\sigma)=\mathbb{E}[Y(\sigma)]$. $S$ denotes the
\emph{tree-oracle} event: some selection sequence over the sampled sets
reaches success. $\sigma^{\star}$ denotes the privileged per-decision counterfactual oracle: at each decision it executes a success-reaching candidate when
one exists, else the anchor. $G=\{Y(\sigma_{\mathrm{g}})=1\}$ is greedy
success.

\paragraph{The verdict-twist view.} Introduce the optimality variable
$\mathcal{O}=\mathbf{1}\{\text{episode success}\}$ as in
control-as-inference \citep{levine2018rlasinference}. For any fixed,
documented continuation rule $c$, the posterior over a candidate given
optimality factorizes as
$p_c(a\mid o_t,p_t,\mathcal{O}{=}1)\ \propto\
\pi(a\mid o_t,p_t)\,\psi^{c}_t(a)$, where
$\psi^{c}_t(a)=\Pr[\mathcal{O}{=}1\mid \text{execute }a,
\text{ then follow }c]$ is the continuation-indexed \emph{optimal
twist} \citep{whiteley2014twisted,zhao2024twisted}. Offline counterfactual evaluation
estimates $\psi^{c}$ for the continuation in its evaluation record; the
critic $\hat\psi$ is trained from those evaluations and semantic
transition labels. We reserve $\psi^{\star}=\psi^{c^{\star}}$ for the
self-consistent tree-oracle continuation. Accordingly,
``success-reaching'' in the results below means
$\psi^{\star}_t(a)>0$; under deterministic counterfactual evaluation,
$\psi^{\star}_t\in\{0,1\}$ and the two notions coincide. Selection among
the policy's samples is therefore importance reweighting toward the
success posterior. Greedy decoding applies no learned reweighting,
\PassCritic{} uses a learned estimate with calibrated acceptance, and the
privileged diagnostic uses counterfactual evaluation. \PassCritic{}
represents its estimate with a four-way verdict and a rank score for
candidates labeled \emph{Progressing}. The verdict also selects the
recovery action.

\assum{A0}{deterministic coupled simulation}
All selectors are evaluated under common random numbers: candidate
draws, environment transitions, and checker outcomes are functions of
the shared seed, so evaluating a candidate is deterministic given the
seed and $\psi^{\star}_t\in\{0,1\}$ on the realized tree. Pointwise
statements (e.g.\ $Y(\sigma^{\star})\ge Y(\sigma_{\mathrm{g}})$) are
with respect to this coupling; expectations over seeds recover the
distributional claims. A0 holds pointwise in seeded simulation. On real
robots, the corresponding statements hold in expectation.

\assum{A3}{execution equivalence of the selection loop}
Executing the constant-anchor selector (candidate 0 at every
decision) through the full candidate-generation loop attains the same
success rate as greedy deployment without the loop. On the confirmatory
\RTConfirmN{}-episode run, direct greedy deployment without the loop attains
\RTConfirmBase{}\% (\RTConfirmBaseCount{}) and the in-loop constant-anchor arm
also attains \RTAnchorPass{}\% (\RTConfirmBaseCount{}).

\subsection{The Exact-Twist Identity}

\assum{A1}{continuation consistency}
For every counterfactually labeled arm, ``success-reaching'' is evaluated under
the same continuation rule $c$ used by that arm at deployment
(identical horizon, chunk length, and subsequent-decision policy). For
the oracle identity, $c=c^{\star}$ is recursively self-consistent:
future decisions again choose a success-reaching candidate whenever one
exists. This clause links the counterfactual values $\psi^c$ to the
backward-recursive tree twist $\psi^{\star}$.

\assum{A2}{oracle dominance}
$\mathrm{SR}(\sigma_v)\le\mathrm{SR}(\sigma^{\star})$ for every
deployable selector $\sigma_v$. This holds when the counterfactual
continuation matches the deployed selector's continuation in A1.

\paragraph{Lemma~1 (exact-twist identity and decomposition).}
(i) $Y(\sigma^{\star})\ge Y(\sigma_{\mathrm{g}})$ pointwise, hence
$h:=\mathrm{SR}(\sigma^{\star})-\mathrm{SR}(\sigma_{\mathrm{g}})\ge 0$.
(ii) For every selector $\sigma$ over the sampled sets,
$Y(\sigma)\le\mathbf{1}\{S\}$ pointwise, so
$\mathrm{SR}(\sigma)\le\Pr[S]$.
(iii) When the oracle arm's counterfactual continuation is the oracle itself
(A1 applied to the oracle arm), ``success-reaching'' is the tree
notion and $\sigma^{\star}$ succeeds \emph{exactly} on $S$:
$\mathrm{SR}(\sigma^{\star})=\Pr[S]$ and
$h=\Pr[S]-\Pr[G]=\Pr[S\wedge\neg G]$.
(iv) If $h>0$, any selector decomposes as
$\mathrm{SR}(\sigma_v)=\mathrm{SR}(\sigma_{\mathrm{g}})+r\,h$ with
$r:=(\mathrm{SR}(\sigma_v)-\mathrm{SR}(\sigma_{\mathrm{g}}))/h$;
$r\le1$ under A2, and $r\ge0$ whenever the selector's net gain is
nonnegative (for \CalAcc{}, Proposition~1 guarantees this up to the
budget: $r\ge(\beta-\alpha)/h$).

\prf We prove (ii) first, then (iii), and obtain (i) as a corollary;
throughout, A0 fixes the realized candidate tree, so pointwise
statements are well defined. (ii) If $Y(\sigma)=1$, the sequence of
choices made by $\sigma$ is itself a witness that some selection
sequence over the sampled sets succeeds, i.e.\ $S$ holds; hence
$Y(\sigma)\le\mathbf{1}\{S\}$ pointwise. (iii) $\le$ is (ii) applied
to $\sigma^{\star}$. For $\ge$: on $S$, define success-reaching by
backward recursion on the realized candidate tree (a candidate is
success-reaching iff some continuation over the sampled sets from it
succeeds). $S$ says a success-reaching candidate exists at the first
decision; if $\sigma^{\star}$ executes a success-reaching candidate at
$t$, the defining continuation witnesses that a success-reaching
candidate exists at $t{+}1$; induction along the horizon reaches
success, so $Y(\sigma^{\star})=\mathbf{1}\{S\}$ pointwise. A1 links the
oracle's counterfactual labels to this self-consistent continuation.
(i) The greedy path's own choices all lie in the sampled sets (the
anchor is a member of $\mathcal{A}_t$), so $G\subseteq S$; by (iii),
$Y(\sigma^{\star})=\mathbf{1}\{S\}\ge\mathbf{1}\{G\}
=Y(\sigma_{\mathrm{g}})$ pointwise, and taking expectations gives
$h=\Pr[S]-\Pr[G]\ge0$. (iv) is algebra; the endpoints follow from A2
and the stated non-negativity. \qed

\paragraph{Scope.} The reported diagnostic uses finite counterfactual
evaluation with a specified continuation. Under A1 it equals the
self-consistent tree oracle; under A2 it bounds deployable selectors.
We report it as a privileged best-of-$K$ diagnostic.

\subsection{Proposition 1: Finite-Sample Override-Risk Control}

\assum{B1}{exchangeability over the calibration distribution}
Calibration episodes $e_1,\dots,e_n$ and the target episode $e_{n+1}$
are exchangeable draws from a common distribution $Q$ with memory off.
Here $Q$ is the offline counterfactual episode distribution on held-out
training tasks. The bound applies to targets from $Q$; the reported
deployment regression rate measures transfer to evaluation tasks.

\assum{B2}{threshold monotonicity}
Regression-freeness is upward closed in the margin threshold $\tau$:
raising $\tau$ (fewer overrides) creates no new regression, and
$\text{acc}_{\infty}\equiv\sigma_{\mathrm{g}}$, so the harm score
$H_e$ below is finite. We check B2 empirically on calibration groups
(\S\ref{app:calib}). The first-override variant of $H_e$ handles any
non-monotone group.

\propst{Finite-sample override-risk control for calibrated acceptance (split conformal)}
Let $(p_{\min},r_{\max})$ denote the offline-selected admission thresholds,
and let the rule override only when
the challenger's margin exceeds $\tau$. For an episode $e$ define the
regression event
$R_e(\tau)=\{Y_e(\sigma_{\mathrm{g}})=1 \wedge Y_e(\text{acc}_\tau)=0\}$
and the harm score
$H_e=\inf\{\tau\ge0:\ R_e(\tau')\ \text{empty for all}\ \tau'\ge\tau\}$.
Set $\hat{\tau}$ to the $\lceil(1-\alpha)(n+1)\rceil$-th smallest value
of $\{H_{e_1},\dots,H_{e_n}\}$ (and $\hat{\tau}=\infty$ if the index
exceeds $n$). Under B1--B2,
\[
\Pr\big[R_{e_{n+1}}(\hat{\tau})\big]\ \le\ \alpha,
\quad\text{hence}\quad
\mathrm{SR}(\text{acc}_{\hat{\tau}})\ \ge\
\mathrm{SR}(\sigma_{\mathrm{g}})-\alpha .
\]
This controls the marginal joint event
$R=\{G\wedge Y(\text{acc})=0\}$, not the conditional harm rate among
greedy-successful episodes. When $\Pr[G]>0$, the latter obeys only
$\Pr[Y(\text{acc})=0\mid G]\le\alpha/\Pr[G]$ without an additional
conditional calibration argument.
Moreover, if $\beta=\Pr[Y(\text{acc}_{\hat\tau})=1 \wedge
Y(\sigma_{\mathrm{g}})=0]$ is the helpful-flip probability, then
$\mathrm{SR}(\text{acc}_{\hat{\tau}})-\mathrm{SR}(\sigma_{\mathrm{g}})
\ge \beta-\alpha$, marginally over calibration and deployment draws.

\prf By B2, $\{R_{e_{n+1}}(\hat\tau)\}\subseteq\{H_{e_{n+1}}>\hat\tau\}$:
if the deployment episode regresses at threshold $\hat\tau$, its harm
score exceeds $\hat\tau$. Under B1 the scores
$H_{e_1},\dots,H_{e_{n+1}}$ are exchangeable, so the standard conformal
quantile argument \citep{vovk2005algorithmic,angelopoulos2023gentle}
gives $\Pr[H_{e_{n+1}}>\hat{\tau}]\le\alpha$ (the rank of $H_{e_{n+1}}$
among $n{+}1$ exchangeable values is uniform). The success-rate bound
follows from
$\mathrm{SR}(\text{acc})=\mathrm{SR}(\sigma_{\mathrm{g}})
-\Pr[R]+\beta$. \qed

Counterfactual labels are generated offline on training tasks before
deployment.

\paragraph{Scope.}
(1) The guarantee applies to the \emph{memory-off} arm. Memory couples
episodes through stored records and is evaluated separately.
(2) The guarantee is marginal over calibration draws, with resolution
$1/(n+1)$; we report $n=$ \CalibN{} calibration episodes and target
$\alpha=$ \CalibAlpha{}.
(3) In the deployed system the margin threshold was selected on
held-out offline counterfactual groups to maximize expected net gain subject to
the regression budget; the conformal statement covers the
regression-budget component of that procedure.
(4) Over $E$ exchangeable target episodes from $Q$, the guarantee
composes linearly in expectation: the expected number of regressed
episodes is at most $\alpha E$; realized counts come from
arms with retained episode-level outcomes.

\paragraph{Margin threshold.} Among override rules
measurable with respect to the challenger margin $M$, suppose the
likelihood ratio of $M$ under harmful versus helpful overrides is
monotone (MLR). Then for any regression budget the margin-threshold
rule maximizes the helpful-flip rate $\beta$ subject to the budget, by
the Neyman--Pearson lemma. Proposition~1 requires B1--B2 but does not
require MLR.

\paragraph{Corollary 1.1 (channel completeness).}
\emph{Proposition~1 bounds the override channel it calibrates. If
deployment intervenes through any further channel that replaces the
anchor without its own calibrated bound, aggregate regression is
bounded only by $\sum_c \rho_c\,\eta_c$ over channels $c$ with
intervention rates $\rho_c$ and worst-case conditional harms
$\eta_c$; an uncalibrated channel contributes an uncontrolled term.}

\emph{Proof.} Let the deployed selector intervene through channels
$c=1,\dots,C$ (override, verdict-routed recovery, re-prompting, \dots), where
channel $c$ has intervention event $I_c$ and marginal joint rate
$\rho_c=\Pr[G\wedge I_c]$; conditional on $G\wedge I_c$, it causes
failure with probability at most $\eta_c$. A
regression event requires at least one intervention that flips a
successful episode, so by the union bound
$\Pr[\text{regress}]\le\sum_{c}\rho_c\,\eta_c$. Proposition~1
calibrates the override channel's term to at most $\alpha$; a channel
with no calibrated bound has unknown $\eta_c$ (possibly $1$), so the
aggregate bound degenerates to $\alpha+\rho_c$ at best and is vacuous
whenever the uncalibrated channel's intervention rate is large.
\hfill$\square$

\noindent Proposition~1 calibrates the memory-off override channel.
Recovery and memory are evaluated empirically.

\subsection{Proposition 2: Sampling Ceiling}

\propst{Support-limited futility and the sampling ceiling}
(i) For every selector $\sigma$ over the sampled candidate sets,
\[
\mathrm{SR}(\sigma)-\mathrm{SR}(\sigma_{\mathrm{g}})\ \le\
\Pr[S\wedge\neg G]\ \le\ \Pr[S]-\Pr[G].
\]
In particular, if the candidate distribution has no success mode on
greedy-failure episodes ($\Pr[S\mid\neg G]=0$), then \emph{no} test-time
selection---learned twist, exact twist, or prompt-diversified within
the same sampling distribution---can improve on greedy.
(ii) Conditional on greedy failure, the anchor has already failed. Let
$M=K{-}1$ stochastic challengers be drawn i.i.d.\ given state $x_t$, and let
$q(x_t)=\Pr[\psi^{\star}_t(a)>0\mid x_t]$ for a single draw. Then
challenger support $s_{\rm ch}(M)=\mathbb{E}_x\big[1-(1-q(x))^M\big]$ is
nondecreasing and concave in $M$, and
$s_{\rm ch}(M)\uparrow\Pr[q(x)>0]$ as $M\to\infty$: sampling exhibits
diminishing returns, and no candidate budget creates support where
$q\equiv0$.
(iii) Quantitatively, if on $S\wedge\neg G$ success requires selecting
a success-reaching candidate at each of $m\ge1$ critical decisions and
the selector picks one with probability at most $\rho$ per critical
decision, then
$\mathrm{SR}(\sigma)-\mathrm{SR}(\sigma_{\mathrm{g}})\le
(\Pr[S]-\Pr[G])\,\rho^{\,m}$.

\prf (i) Pointwise, $Y(\sigma)\le\mathbf{1}\{S\}$ (Lemma~1(ii))
and $Y(\sigma)\ge0$, while on $G$ the coupled greedy already succeeds;
so the gain is supported on $S\wedge\neg G$ and bounded by its
probability. (ii) Conditional on $x$, the forward difference is
$s_x(M{+}1)-s_x(M)=q(x)\,(1-q(x))^{M}\ge0$ and is nonincreasing in
$M$, so $M\mapsto s_x(M)$ is nondecreasing and concave; both
properties survive the expectation over $x$. Monotone convergence
gives $s_x(M)\to\mathbf{1}\{q(x)>0\}$, hence
$s_{\rm ch}(M)\to\Pr[q>0]$; when $q(x)=0$, $s_x(M)=0$ for every $M$.
(iii) multiplies the per-critical-decision selection probability along
the required sequence (chain rule over the conditioning history). \qed

\paragraph{Corollary 2.1 (per-decision effect of unselected diversity).}
Per decision let the anchor succeed with
probability $p_{\rm g}(x)$ and a single challenger draw with probability
$q(x)$ as in Proposition~2(ii). Uniform random-of-$K$ picks the anchor
with probability $1/K$ and a challenger otherwise, so its per-decision
continuation probability is
\begin{align*}
p_{\rm rand}(x)&=\tfrac1K\,p_{\rm g}(x)+\big(1-\tfrac1K\big)q(x)\\
&=p_{\rm g}(x)-\big(1-\tfrac1K\big)\big(p_{\rm g}(x)-q(x)\big).
\end{align*}
\prf The identity follows immediately from uniform selection. It is a
per-decision statement. If the challenger continuation probability does not
exceed the anchor probability at every reachable decision history, uniform
random selection cannot improve the corresponding continuation probability.
On histories where $p_{\rm g}(x)>0$, its per-decision multiplicative factor
relative to the anchor is
\[
1-\left(1-\frac{1}{K}\right)
\frac{p_{\rm g}(x)-q(x)}{p_{\rm g}(x)},
\]
so a deficit may compound across multiple decisions. An average one-step
condition such as $\mathbb{E}[q-p_{\rm g}]<0$ alone does not determine the
episode-level ordering. A verdict-gated selector instead preserves the anchor
unless an admitted challenger clears the calibrated margin, retaining $\max$-like rather
than mixture-like behavior up to verdict error. \qed

\paragraph{Instantiation.} Strong bases: RoboTwin~2.0 anchor
\RTConfirmBase{}\% vs.\ random-of-$K$ \RTRandomK{}\%; ManiSkill3-RL \MSRlBase{}\% vs.\
\MSRlRandom{}\% (\MSRlRandomCount{}). Weak-to-matched bases:
ManiSkill3-SFT random-of-$K$ has a positive point estimate on its paired base block (19/25
vs.\ 15/25), and CALVIN random-of-$K$ (\CalvinRandomK{}) falls below the critic arm
(\CalvinCritic{})---the same candidate pool produces different chain outcomes depending
on whether selection is random or phase-aware. The observed point-estimate
pattern is consistent with the per-decision identity: random mixing is most
harmful where the anchor--challenger gap is largest, which is also where the
calibrated acceptance makes anchor preservation most consequential.

\subsection{Proposition 3: Memory and Reachable Proposal Support}

\assum{C1}{prompt-invariance of observed support at fixed sampling}
Within the deployment prompt family $\mathcal{P}$ (task instruction
$+$ progress line $+$ verdict-specific recovery-instruction variants), per-decision support is
approximately unchanged under the fixed probe sampler: for every tested
$p\in\mathcal{P}$,
$\Pr[\exists a\in\mathcal{A}_t:\psi^{\star}_t(a)>0\mid p]$ equals its
empirical value under the base prompt. This is a finite \emph{measured}
premise, not an a priori identity: the prompt-mixing probe of
Appendix~\ref{app:negative} (pairwise-$L_2$ lift \ProbeRTLift{}) tests prompt-side changes at its
declared budget and does not observe an expansion. C1 says nothing about
memory's separate reweighting of seed families.

\propst{Within-run memory is capped by the reachable prompt--family oracle}
Let $\mathcal{F}$ be the declared seed-family set that memory may
reweight, let $\mathcal{U}=\mathcal{P}\times\mathcal{F}$, and let
$S_{\mathcal{U}}$ be the tree-oracle event over the enlarged decision
process in which prompt and family mixtures may be chosen from
$\mathcal{U}$ as a function of run history before stochastic challengers
are drawn. Any within-run memory mechanism acting through (i) verdict features in the critic, (ii) prompt-conditioned resampling, and (iii)
seed-family reweighting satisfies
\[
\mathrm{SR}(\sigma_{\mathrm{mem}})-\mathrm{SR}(\sigma_{\mathrm{g}})
\ \le\ \Pr[S_{\mathcal{U}}]-\Pr[G].
\]
The cap is strong but deliberately reachable-family relative: within-run
memory may change the proposal mixture, yet it cannot beat an oracle
allowed the same declared prompt and seed-family choices.

\prf If $Y(\sigma_{\mathrm{mem}})=1$, the realized run---its prompt and
family choices and its selections over the realized draws---is itself a
witness path in the enlarged tree, so $S_{\mathcal{U}}$ holds
(Lemma~1(ii) applied to the enlarged process); on $G$ the
coupled greedy already succeeds, giving the cap. No equality to the
base event $S$ is required. \qed

\paragraph{Interpretation.} Proposition~3 bounds memory performance by
the proposals reachable through the prompt and seed families. Typed
verdicts can change the family mixture and the selected proposal. If
these controls enlarge the reachable set, $S_{\mathcal U}$ enlarges with
it.

\subsection{Descriptive Analyses}
\label{app:descriptive}

The following analyses describe critical decisions, self-judgment, and
recovery triggers.

\paragraph{Critical-decision error and realized gain (descriptive).}
On $S\wedge\neg G$, let $L$ be the number of \emph{critical} decisions at
which success requires selecting a success-reaching candidate, with valid
bounds $m_{\rm L}\le L\le m_{\rm U}$, and let $\varepsilon_{\rm total}$
bound the pipeline's per-critical-decision end-to-end error (wrong
verdict, admission rejection, or conditional-ranking failure). Chaining
the $L$ decisions and subtracting the override budget of Proposition~1
gives the realization floor
$r\ge(1-\varepsilon_{\rm total})^{m_{\rm U}}-\alpha/h$, while
Proposition~2(iii) gives the matching ceiling
$\mathrm{SR}(\sigma)-\mathrm{SR}(\sigma_{\mathrm{g}})\le
(\Pr[S]-\Pr[G])\,q_{\mathrm{hi}}^{\,m_{\rm L}}$. Instantiated on
RoboTwin~2.0 with $\varepsilon_{\rm total,U}=\OffVerdictErrUCB{}$ (a
pooled one-sided 95\% Clopper--Pearson bound on 6 failures among 56
task-blind critical-decision groups) and
$(m_{\rm L},m_{\rm U})=(\CriticalCountLower,\CriticalCountUpper)$ from
offline counterfactual counts, the plug-in gain floor is \PropFiveLower{}
points (Table~\ref{tab:predictconfirm}). Formed before online
aggregation, the per-task prediction correlates positively but not
significantly with realized gain over \TaskCorrelationN{} tasks (Spearman
$0.32$, $p{=}0.37$; Pearson $0.55$, $p{=}0.10$), so we treat the
decomposition as descriptive. Its qualitative reading survives:
realization decays geometrically with the critical-decision count, which
is the structural argument for phase-conditioned verification and
predicts that gains concentrate on deep completions---consistent with
the CALVIN depth profile in the main paper.

\paragraph{Self-judgment informativeness (audited).}
Phase-aligned retrieval ranks candidate families by the critic's
self-judged endorsement rates. Under the auditable noise model of C2
(\S\ref{app:assumptions}), with class-conditional endorsement means
$\mu_1,\mu_0$ and gap $\Delta=\mu_1-\mu_0$, a Hoeffding argument yields
an informativeness transition at $\Delta=0$: for $\Delta>0$ the endorsed
family is wrong with probability at most $|F|\,e^{-N_{\min}\Delta^{2}/2}$
over the $|F|$ recorded families with minimum record count $N_{\min}$, so
identification improves exponentially in records, whereas for $\Delta<0$
the same rule converges to the wrong class. Memory scale is therefore not
the binding constraint; the sign and size of $\Delta$ are, which is why
the record schema stores the critic's own verdict rather than any
environment signal. The audit measures $\Delta=\MemDelta{}$ (CI
\MemDeltaCI{}); shuffling judgments collapses the gap to
\MemShuffleDelta{} and returns performance to \RTMemoryShuffled{}\%. In
either regime the memory arm obeys the reachable-family cap of
Proposition~3.

\paragraph{Recovery as adaptive resampling (hypothesis).}
Bounded recovery adds up to $B$ extra rounds of $M$ challenger draws when
triggered. Under C1 it raises per-decision challenger support from
$s_{\rm ch}(M)$ to at most $s_{\rm ch}((B{+}1)M)$, with pointwise
increment $(1-q)^{M}\big[1-(1-q)^{BM}\big]$: the increment vanishes at
$q=0$ (recovery cannot rescue futility) and is maximized in the
low-but-nonzero-support region $q^{*}=\Theta(1/M)$. Recovery therefore
beats spending the same expected draws uniformly across decisions iff its
semantic trigger---no \emph{Progressing} candidate admitted---enriches for that
region. Two measurements are consistent with this condition. Recovery
candidates raise the privileged oracle from \RTConfirmOracle{}\% to
\RTOracleRecovery{}\%, and with an average of \RTCandPerDecision{} candidates
per decision, the controller outperforms blind resampling under the same
budget by \RTRoutedVsBlindRecoveryXDelta{} points. The recovery channel enters
Corollary~1.1 as the term
$\rho_{\mathrm{recovery}}\eta_{\mathrm{recovery}}$, and the paired routing
contrast in Table~\ref{tab:extra-selectors} provides the corresponding online measurement,
which improves success by \RTRoutedVsBlindRecoveryXDelta{} points over
\RTRecovN{} episodes ($p{=}\RTRoutedVsBlindRecoveryXP{}$) and by
\RTRoutedStatesDelta{} points on the \RTRecovStatesN{} states where no
candidate passes semantic admission.

\subsection{Empirical Status of the Assumptions}
\label{app:assumptions}

\begin{description}\setlength\itemsep{2pt}
\item[A0 (deterministic coupled simulation)] In seeded simulation,
draws, transitions, and checkers are functions of the shared seed, so
the coupling holds pointwise. On real robots the corresponding statements
hold in expectation.
\item[A1 (continuation consistency)] The offline counterfactual record specifies
chunk length, horizon, and a continuation rule $c$ for every label.
The tree-oracle identity requires a recursively self-consistent
continuation $c^{\star}$. Other continuations estimate $\psi^c$.
\item[A2 (oracle dominance)] This modeling assumption compares the
finite counterfactual diagnostic with all deployable selectors. The
tables therefore label the measured quantity as a privileged diagnostic.
\item[A3 (execution equivalence)] The constant-anchor control on
RoboTwin~2.0 matches direct greedy on the confirmatory \RTConfirmN{}-episode comparison
(\RTAnchorPass{}\% vs.\ \RTConfirmBase{}\%, \RTConfirmBaseCount{} in both arms).
\item[B1 (exchangeability over $Q$)] Calibration groups are
exchangeable within $Q$ under a fixed policy, critic, and memory-off
controller. Deployment regression is compared with $\alpha$ to measure
behavior outside the calibration data. The memory experiment is analyzed
separately because its episodes are coupled through stored records.
\item[B2 (threshold monotonicity)] Checked empirically on calibration
groups by sweeping $\tau$ upward and testing that the set of regressed
episodes shrinks monotonically. The sweep confirms B2. The
first-override harm score covers non-monotone groups.
\item[C1 (fixed-sampler prompt invariance)]
The prompt-mixing probe of Appendix~\ref{app:negative} provides a finite
geometric-diversity diagnostic, and pairwise-$L_2$ diversity does not increase
at the tested budget. C1 remains
a conditional assumption about success-reaching support.
\item[C2 (self-judgment quality)] Branch-counterfactual labels give
$\mu_1=\MemMuOne{}$ (CI \MemMuOneCI{}), $\mu_0=\MemMuZero{}$ (CI
\MemMuZeroCI{}), and $\Delta=\MemDelta{}$ (CI \MemDeltaCI{}). Shuffling
judgments reduces the gap to \MemShuffleDelta{} and removes the memory gain.
\item[D1 (critical-decision structure)] Seed-paired counterfactual evaluation on
$S\wedge\neg G$ yields confidence bounds $m_L=\CriticalCountLower$ and
$m_U=\CriticalCountUpper$ for the confirmatory tasks.
\end{description}

\subsection{Relation to Twisted SMC, Conformal, and Selective
Prediction}

\paragraph{Relation to twisted SMC.} The probability of future success
acts as the twist function in sequential Monte Carlo
\citep{whiteley2014twisted,zhao2024twisted} and as an optimality factor in
control-as-inference \citep{levine2018rlasinference}. Our controller uses
this idea to rank $K$ candidates at each decision. Offline
counterfactual evaluations provide training targets, calibrated
acceptance limits harmful overrides, and memory updates the critic
feature and seed-family mixture from self-assessed outcomes.

\paragraph{Relation to conformal and selective prediction.}
Proposition~1 applies split-conformal calibration
\citep{vovk2005algorithmic,lei2018conformal,angelopoulos2023gentle} to an
episode-level harm score. The calibrated margin acts as an abstention
rule: the controller either overrides the anchor or keeps it, as in
selective prediction \citep{geifman2017selective}. The result assumes
exchangeability over $Q$ and monotonicity with respect to the margin;
B1 and B2 report the corresponding checks.

\section{Candidate Generation and Progress Conditioning}
\label{app:pgprompt}

\subsection{Progress Graph}

Each benchmark task is compiled into a small directed acyclic graph
of stages (e.g.\ a pick-and-place task decomposes into reach
$\rightarrow$ grasp $\rightarrow$ transport $\rightarrow$ place).
The stage set and ordering are extracted by an LLM (\DAGLLMModel{}; Appendix~\ref{app:llm-extraction}) from the public task
specification, reaching \DAGLLMStageAgree{}\% stage-set and \DAGLLMOrderAgree{}\% topological-ordering agreement across all \DAGLLMTasks{} tasks (Table~\ref{tab:dag-agreement}).

\begin{table}[!ht]
\centering
\small
\setlength{\tabcolsep}{4pt}
\begin{tabular*}{\columnwidth}{@{\extracolsep{\fill}}cccc@{}}
\toprule
Tasks & Stage-set (\%) & Ordering (\%) & Exact task (\%) \\
\midrule
\DAGLLMTasks{} & \DAGLLMStageAgree{} & \DAGLLMOrderAgree{} & \DAGLLMExactTask{} \\
\bottomrule
\end{tabular*}
\caption{LLM DAG extraction agreement. A \DAGLLMModel{} extracts each task DAG from the public task specification using a two-pass protocol (Appendix~\ref{app:llm-extraction}). Stage-set agreement is Jaccard similarity between the LLM-proposed stage set and the reference. Topological-ordering agreement is the fraction of edge pairs with correct precedence, and the exact-task rate is the fraction of tasks whose stage set and ordering are both correct.}
\label{tab:dag-agreement}
\end{table}

A progress estimator predicts stage completion from the current RGB
observation. Traversing these predictions in topological order gives the
current frontier. The frontier supplies the progress clause in the prompt,
the critic's progress-graph feature, and the stage field in memory. Each
benchmark task uses 3--6 stages.

\subsection{Prompt Construction}

The rendered prompt contains the task instruction and a short statement
of current progress. During recovery, it also contains one
verdict-specific instruction. The code repository includes the templates.
\begin{itemize}\setlength\itemsep{1pt}
\item \textbf{Task instruction}: preserves the policy's standard task
      description.
\item \textbf{Progress clause}: identifies the active stage used to
      distinguish \emph{Premature}, \emph{Progressing}, and
      \emph{Redundant} candidates.
\end{itemize}

\subsection{LLM DAG Extraction}
\label{app:llm-extraction}

Task DAGs are extracted by \DAGLLMModel{} using a two-pass
protocol. The first pass converts each task instruction into a strict
JSON task DAG (nodes with snake\_case descriptions, directed edges)
with 1--7 high-level action or verification nodes, preserving parallel
branches. The output format is validated structurally (acyclic graph
with valid endpoints). A second compression pass is triggered when the first pass produces an invalid or oversized draft (more than 7 nodes), or when the task is bimanual (RoboTwin~2.0). This pass rewrites the draft into a compact high-level DAG with at most 7 nodes. It merges pose calculations, retries, and gripper primitives, while preserving the essential physical outcomes and the parallel dependencies.
The second pass receives the task instruction and the first draft. If
both passes produce structurally invalid graphs, structural repair is
applied to the first draft. The two-pass protocol reaches
\DAGLLMStageAgree{}\% stage-set
and \DAGLLMOrderAgree{}\% topological-ordering agreement across all
\DAGLLMTasks{} tasks; \DAGLLMExactTask{}\% of tasks produce a DAG that
is both stage-set and ordering perfect relative to the human-authored
reference (Table~\ref{tab:dag-agreement}). The complete prompt text is included in the
code repository.

\subsection{Sampling and Seed Families}

Each set contains the default-decode anchor and $M=K{-}1$ stochastic
challengers drawn from independently seeded noise under this prompt.
Challenger seeds are grouped into
\emph{families}, which are recorded with each candidate. \DualMem{}
reweights these families and can trigger recovery earlier at stages with
recorded failures. Bounded recovery appends the recovery instruction and
resamples, up to two rounds per decision. With
$B{=}2$ extra
rounds of $M=K{-}1$ challenger draws, challenger support at a triggered
decision rises from $s_{\rm ch}(M)$ to at most $s_{\rm ch}(3M)$, the
increment concentrated at decisions with per-draw success probability
$\Theta(1/M)$. Memory changes the mixture over the declared seed
families.

\subsection{Role of the Progress-Conditioned Prompt}

The \PGPrompt{} tells the policy which task stage is active. \PassCritic{}
uses the same stage to compare each candidate with current progress.
During recovery, the prompt adds one instruction associated with the
dominant failure verdict.

\section{\PassCritic{}: Semantic Targets, Features, and Calibration}
\label{app:verifier}

\PassCritic{} is a structured pre-action critic. Its shared trunk relates the current
observation, current stage, candidate chunk, candidate set,
and retrieved experience. The phase and feasibility estimates determine
the semantic verdict. Rank orders candidates labeled \emph{Progressing},
candidate-wise recovery risk filters unsafe challengers, and the aggregate
failure-verdict distribution selects the recovery route.

\subsection{Semantic Targets and Verdicts}

For candidate $a^{(k)}$, let $c_t^{(k)}$ denote the predicted phase
category in $\{\text{past},\text{frontier},\text{future}\}$, and let
$f_t^{(k)}$ denote whether a candidate targeting the frontier can realize its
intended transition under the current observation. The deployed
verdict uses the following exhaustive priority rule:
\[
v_t^{(k)}=\begin{cases}
\mathrm{Redundant}, & c_t^{(k)}=\text{past},\\
\mathrm{Premature}, & c_t^{(k)}=\text{future},\\
\mathrm{Infeasible}, & c_t^{(k)}=\text{frontier},\ f_t^{(k)}=0,\\
\mathrm{Progressing}, & c_t^{(k)}=\text{frontier},\ f_t^{(k)}=1.
\end{cases}
\]
We determine the phase relation first. Past and future candidates are labeled
\emph{Redundant} and \emph{Premature}; feasibility separates
\emph{Infeasible} from \emph{Progressing} at the current frontier. The critic
directly predicts each candidate's relation to the current frontier.
Low-confidence candidates are not admitted; if none remain, the controller
follows the bounded recovery rule before falling back to the anchor. The same action
may therefore receive a different verdict as the task advances.

Let $\widehat p_k^{\rm prog}$ denote the probability assigned to the
\emph{Progressing} verdict. The admission rule uses this probability, and
the recovery rule uses the full four-way distribution.

\begin{table}[!ht]
\centering
\small
\setlength{\tabcolsep}{3pt}
\begin{tabularx}{\columnwidth}{@{}l>{\raggedright\arraybackslash\hsize=1.000\hsize}Xl@{}}
\toprule
Verdict & Semantic condition & Control use \\
\midrule
Progressing & current-stage transition is realizable & admit / act \\
Premature & future target or missing prerequisite & re-establish / defer \\
Redundant & target is already satisfied & suppress / refresh \\
Infeasible & current-stage transition is not realizable & resample / abstain \\
\bottomrule
\end{tabularx}
\caption{\PassCritic{} verdict semantics and their control responses.}
\label{tab:semantic-targets}
\end{table}

Offline counterfactual evaluation supplies the rank and recovery-risk
targets. Predicate transitions supply the phase and feasibility targets.
Synthetic perturbations provide hard examples with similar low-level
action statistics. Rank orders admitted candidates, while recovery risk
filters them.

\subsection{Ranking Study and Data Splits}

\begin{table}[!ht]
\centering
\small
\setlength{\tabcolsep}{4pt}
\begin{tabular*}{\columnwidth}{@{\extracolsep{\fill}}lc@{}}
\toprule
Scorer & Hard-slice top-1 (\OffGroups{}g) \\
\midrule
Random & \OffRandom{} \\
Gripper heuristic & \OffHeuristic{} \\
\PassCritic{} (deployed, task-disjoint) & \textbf{\OffVtwoBlind{}} \OffVtwoBlindCI{} \\
\bottomrule
\end{tabular*}
\caption{Offline ranking study. Top-1 is the probability that
the selected candidate is success-reaching. Random is the expected
accuracy of uniform selection over the \OffGroups{} scorable groups.
The gripper and \PassCritic{} rows report empirical top-1 accuracy;
the bracket is a 95\% Wilson interval. The task-disjoint hard slice
contains groups with at most 50\% positive candidates and at least one
success-reaching candidate.}
\label{tab:offline}
\end{table}

\paragraph{Matched factorial study.} The online study crosses scalar
versus four-way output with ungated versus anchor-gated selection on the
same \RTConfirmN{} episode pairs. All cells use the same critic,
features, candidates, seeds, and training data. Each gated cell calibrates
its margin with Algorithm~\ref{alg:harm-calibration}. Recovery and memory
are disabled. Under calibrated acceptance, success rises from
\RTScalarGated{}\% to \RTTypedGated{}\% (exact
$p{=}\RTTypedGatedP$, CI \RTTypedGatedCI{}).

\subsection{Feature Inventory ($d=\FeatDim$)}

\begin{table}[!ht]
\centering
\small
\setlength{\tabcolsep}{3pt}
\begin{tabularx}{\columnwidth}{@{}>{\raggedright\arraybackslash\hsize=0.732\hsize}X>{\raggedright\arraybackslash\hsize=1.268\hsize}Xc@{}}
\toprule
Family & Encodes & Dim \\
\midrule
Action chunks & fixed-length encoding of the policy-output action sequence and its context within $\mathcal{A}_t$ & 160 \\
Progress-graph state & current stage and predicate states from \PGPrompt{}'s task graph & 40 \\
Task instruction & L2-normalized frozen CLIP ViT-B/32 text embedding, linearly projected & 64 \\
Candidate-conditioned image & CLIP ViT-B/32 features from all current views, fused with the encoded action chunk & 128 \\
Memory alignment & agreement between the candidate and phase-matched memory records & 24 \\
\midrule
Total & & \FeatDim \\
\bottomrule
\end{tabularx}
\caption{The five feature blocks used by \PassCritic{}.}
\label{tab:features}
\end{table}

As shown in Figure~\ref{fig:framework}, the representation contains five inputs;
Table~\ref{tab:features} lists their dimensions.
The policy action expert outputs
$a_t^{(k)}\in\mathbb R^{H\times d_a}$. We normalize each action channel,
then compute its mean, minimum, maximum, endpoint change, and gripper
statistics over the chunk. We also compute its normalized difference
from the other candidates in $\mathcal A_t$. Concatenating and projecting
these values gives $q_{\rm action}^{(k)}\in\mathbb R^{160}$.

The image feature is candidate-conditioned. The CLIP ViT-B/32 encoder
keeps the final-layer patch tokens and their positions for each camera
view. A query from $q_{\rm action}^{(k)}$ and the current frontier pools
these tokens into $q_{\rm image}^{(k)}\in\mathbb R^{128}$. Retrieval
alignment maps candidate--record agreement to $q_{\rm mem}^{(k)}$ and
returns the zero vector when no matching record is available. The
progress estimator below uses a separate mean-pooled visual
representation.

\subsection{Architecture and Supervision}

A shared-trunk MLP predicts phase and feasibility and returns two scalar
readouts: rank and recovery risk. Phase and feasibility determine the
four-way verdict defined above. The \FeatDim{}-dimensional input passes
through three fully connected layers of width 256 with GELU activations.
Training combines a listwise ranking loss with phase, feasibility, and
recovery-risk losses. The training data contain task-disjoint candidates
and counterfactual outcomes; CALVIN uses the scene-disjoint
ABC$\rightarrow$D split.

\subsection{Learned Progress-Estimate Quality}
\label{app:frontier-quality}

\begin{figure}[!ht]
\centering
\includegraphics[width=0.99\columnwidth]{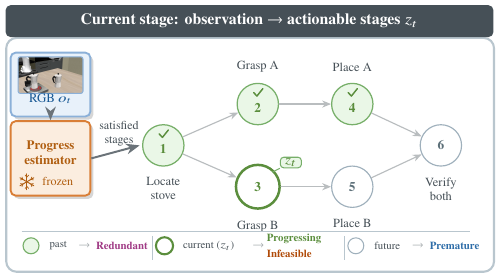}
\caption{The progress frontier grounds each verdict in task phase.
The progress estimator marks completed stages from the current RGB
observation, and graph traversal yields the current frontier $z_t$.
Candidates targeting past stages are \emph{Redundant}, candidates
targeting future stages are \emph{Premature}, and frontier candidates are
\emph{Progressing} or \emph{Infeasible}.}
\label{fig:frontier}
\end{figure}

The progress estimator is trained by us and shared across tasks. The same
CLIP ViT-B/32 image encoder embeds each current and reference camera view.
We average embeddings over views and concatenate the current image embedding,
its difference from the reference embedding, and the CLIP embedding of the
combined task--stage description. The resulting $3\times512=1536$ features
are mapped by a $1536{\rightarrow}256{\rightarrow}1$ MLP with a sigmoid output
to a per-stage completion probability.

On \FrontierEvalN{} held-out examples, the estimator reaches
\FrontierStageAcc{}\% stage accuracy and \FrontierExactMatch{}\%
current-stage exact-match accuracy.

\subsection{Critic-to-Decision Wiring}

The exposed critic interface is
\[
\bigl(v_t^{(k)},s_k,\widehat r_k\bigr)
=\operatorname{PassCritic}(x_t^{(k)}).
\]
Here, $v_t^{(k)}$ denotes the semantic verdict, $s_k$ denotes the rank
score, and $\widehat r_k$ indicates predicted recovery risk. Internally,
$\widehat{\boldsymbol p}^{\rm phase}_k$ denotes the
past/frontier/future distribution, and $\widehat p^{\rm feas}_k$ indicates
the feasibility probability. Their roles are:
\begin{itemize}\setlength\itemsep{1pt}
\item The phase and feasibility estimates determine $v_t^{(k)}$ by the
      mapping above. Their probabilities also define
      $\widehat p_k^{\rm prog}$.
\item The rank score $s_k$ orders
      candidates whose verdict is \emph{Progressing}; its margin over
      the anchor feeds the calibrated margin threshold $\tau$.
\item The recovery risk $\widehat r_k$ enters the admission rule. When the
      admissible set is empty, the four-way verdict distribution selects
      the bounded recovery route.
\end{itemize}
The executable admissible set is
\[
\begin{aligned}
\mathcal F_t=\{k>0: & v_t^{(k)}=\mathrm{Progressing},\
\widehat p_k^{\rm prog}\ge p_{\min},\\
&\widehat r_k\le r_{\max}\}.
\end{aligned}
\]
After semantic admission, rank selects
$k^*=\arg\max_{k\in\mathcal F_t}s_k$. If $\mathcal F_t=\emptyset$, the
set-level verdict is:
\[
\begin{aligned}
\mathcal C_{\rm fail}
&=\{\mathrm{Premature},\mathrm{Redundant},
       \mathrm{Infeasible}\},\\
\widehat v_t^{\rm set}
&=\arg\max_{c\in\mathcal C_{\rm fail}}
  \sum_k p(v_t^{(k)}=c),
\end{aligned}
\]
with a fixed conservative tie order
\emph{Infeasible} $\succ$ \emph{Premature} $\succ$ \emph{Redundant}. It routes bounded resampling,
re-establish/defer, or suppress/refresh, respectively.

\subsection{Threshold Calibration and the B2 Check}
\label{app:calib}

Thresholds are calibrated on held-out counterfactual groups. The margin
$\tau$ uses the episode-level harm-score procedure below, while
$p_{\min}$ and $r_{\max}$ control semantic confidence and recovery risk.
The B2 sweep confirms that regression groups shrink monotonically as
$\tau$ increases.

\subsection{Override-Risk Guarantee}
\label{app:gate-guarantee}

\paragraph{Definitions.}
For episode $e$, let $\sigma_{\mathrm g}$ denote the anchor policy,
let $Y_e(\sigma_{\mathrm g})\in\{0,1\}$ be its episode-success indicator, and
let $Y_e(\operatorname{acc}_{\tau})\in\{0,1\}$ be the success indicator of
the acceptance rule deployed with margin threshold $\tau$. Define the regression event
\[
R_e(\tau)=
\{Y_e(\sigma_{\mathrm g})=1\ \wedge\
Y_e(\operatorname{acc}_{\tau})=0\}
\]
and the episode harm score
\[
H_e=\inf\{\tau\ge0:\ R_e(\tau')=\varnothing
\ \text{for every}\ \tau'\ge\tau\}.
\]
Here $R_e(\tau')=\varnothing$ means that the regression event does not occur
for episode $e$ at threshold $\tau'$.

\paragraph{Operational calibration.}
For each held-out calibration episode, offline counterfactual labels identify
the set of challenger margins associated with overrides that lose an episode
won by the anchor. Under the monotonicity check above, $H_e$ is the largest such
margin, with $H_e=0$ when no such override exists. Because deployment overrides
only when the margin is strictly greater than $\tau$, setting $\tau=H_e$
suppresses every harmful override observed in episode~$e$. We use
$n=\CalibN{}$ and $\alpha=\CalibAlpha{}$.

\begin{algorithm}[tb]
\caption{Harm-score calibration for the acceptance threshold}
\label{alg:harm-calibration}
\begin{enumerate}\setlength\itemsep{1pt}
\item \textbf{Input:} $n$ held-out offline counterfactual calibration episodes
      disjoint from the reported evaluation split (memory off), regression budget
      $\alpha$, pre-fixed feasibility/risk screens $(p_{\min},r_{\max})$.
\item For each calibration episode $e$, use the counterfactual outcome labels of its decision groups. For every override, record the challenger margin and whether executing the challenger, with its continuation, loses an episode that the anchor path wins. Set $H_e$ to the largest margin among these harmful overrides ($H_e=0$ if there are none).
\item Sort $\{H_{e_1},\dots,H_{e_n}\}$; set $\widehat\tau$ to the
      $\lceil(1-\alpha)(n+1)\rceil$-th smallest (or $\infty$ if the
      index exceeds $n$, i.e.\ the rule never overrides).
\item \textbf{Output:} deploy an override only when the challenger margin is
      strictly greater than $\widehat\tau$, with pre-fixed
      $(p_{\min},r_{\max})$; report $(n,\alpha)$.
\end{enumerate}
\end{algorithm}

\paragraph{Finite-sample guarantee.}
Let calibration episodes $e_1,\ldots,e_n$ and
a target episode $e_{n+1}$ be exchangeable draws from a distribution $Q$,
with fixed policy and critic parameters and memory off. Assume that raising the
margin threshold $\tau$ cannot create a new harmful override and that
$\tau=\infty$ always preserves the anchor. Set $\widehat\tau$ to the
$\lceil(1-\alpha)(n+1)\rceil$-th smallest (or $\infty$ if the index exceeds
$n$). Then
\[
\Pr[R_{e_{n+1}}(\widehat\tau)]\le\alpha,
\qquad
\mathrm{SR}(\mathrm{acc}_{\widehat\tau})
\ge \mathrm{SR}(\sigma_{\mathrm g})-\alpha.
\]

\paragraph{Proof.}
Monotonicity and the strict deployment rule give
$R_{e_{n+1}}(\widehat\tau)\subseteq
\{H_{e_{n+1}}>\widehat\tau\}$. Exchangeability makes the rank of the target
harm score among $n+1$ scores uniform, so the split-conformal quantile bound
gives probability at most $\alpha$~\citep{vovk2005algorithmic,angelopoulos2023gentle}.
The success-rate statement follows by subtracting the marginal regression
event from anchor success. \hfill$\square$

\paragraph{Scope.}
The result controls the marginal memory-off override event for targets
from $Q$. Recovery, memory, and cross-benchmark transfer are measured
empirically.

\subsection{Offline Study: Construction Details}

The offline study evaluates the deployed critic on decision
groups with ground-truth offline counterfactual outcomes. Construction:
\begin{itemize}\setlength\itemsep{1pt}
\item \textbf{Hard slice}: the \OffGroups{} scorable groups
      with $\le$50\% positive candidates and at least one
      success-reaching candidate (Table~\ref{tab:offline});
      these are the decisions that decide episodes.
\item \textbf{Metric}: top-1 = probability that the scorer's chosen
      candidate is success-reaching; 95\% Wilson CIs over
      groups.
\end{itemize}
The deployed critic reaches \OffVtwoBlind{}\% (CI \OffVtwoBlindCI{}) on
the hard slice using a task-disjoint split.

\section{\DualMem{}: Records, Lifecycle, and \PARetr{}}
\label{app:memory}

Online memory is the per-episode buffer of recent decisions and frontier
changes. Offline memory is the consolidated per-task store that survives
episode boundaries. Their write--consolidate--retrieve cycle provides the
closed-loop reuse of verdicts evaluated by the sequential within-task
protocol and mechanism controls.

\paragraph{Paired statistics.}
All memory arms run on the same \RTMemoryN{} episode seeds (100 per
task), so every contrast is paired per episode. Off vs.\ on: memory
rescues 45 episodes and harms 24 (net $+$21), exact McNemar
$p{=}\RTMemoryMcNemarP{}$; the task-bootstrap 95\% CI is
$[+0.40,\,+3.71]$\,pp. Eight of ten tasks improve
($p{=}\RTMemoryWilcoxonP{}$). Full vs.\ shuffled judgments: 51 vs.\ 31
discordant episodes (net $+$20), exact McNemar
$p{=}\RTMemoryShuffledP{}$.

\subsection{Record Schema}

\begin{table}[!ht]
\centering
\small
\begin{tabularx}{\columnwidth}{@{}l>{\raggedright\arraybackslash\hsize=1.000\hsize}X@{}}
\toprule
Field & Producer \\
\midrule
stage & \PGPrompt{} progress-graph current stage at write time \\
candidate family & generation metadata (seed family, recovery round) \\
action summary & compact pre-action statistics of the executed chunk, used for retrieval similarity \\
critic judgment & \PassCritic{} four-way verdict, semantic posteriors, and auxiliary rank/risk of the executed candidate \\
self-assessed outcome & progress-graph delta after execution, estimated from stage predicates and the critic \\
\bottomrule
\end{tabularx}
\caption{Memory record fields and their sources.}
\label{tab:memschema}
\end{table}

Each record stores the stage, candidate family, action summary, critic
output, and observed frontier change.

\subsection{Lifecycle}

One record is written per decision. At episode end, records are
consolidated into the per-task experiential store (deduplicated by
stage and family, outcome-weighted). In later episodes of the same
task, \PARetr{} retrieves a small set of records at the current stage,
ranked by cosine similarity between action summaries. Older records move
to the archive when the active window is full. Each task starts with an
empty store, and later episodes reuse records from earlier episodes of
the same task. This cross-episode loop is illustrated in main-paper
Figure~\ref{fig:motivation}(b), with its lifecycle detailed in
Figure~\ref{fig:memlife}.

\subsection{Two Influence Pathways}

Retrieved records update the critic's memory feature and reweight
candidate seed families. The memory feature summarizes
agreement with earlier decisions at the same stage. Generation bias gives
more weight to candidate families with better recorded outcomes and can
trigger recovery earlier after repeated failures.

\subsection{Budget Parity}

\begin{figure}[!ht]
\centering
\includegraphics[width=0.85\columnwidth]{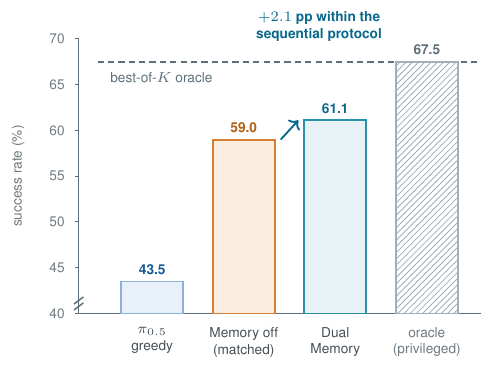}
\caption{\DualMem{} within the sequential protocol. The
memory-off controller and full framework use the same 1{,}000 sequential
episodes and differ by \RTMemoryDelta{} points. Greedy and best-of-$K$
values come from the separate paired protocol.}
\label{fig:memgain}
\end{figure}

The memory study uses 100 sequential episodes for each of the 10
RoboTwin~2.0 tasks (\RTMemoryN{} episodes). Memory resets at task
boundaries and accumulates across episodes of the same task. The
memory-off, shuffled-judgment, retrieval-only, generation-only, and
full-memory arms use the same episodes and candidate budgets.
The mean retrieved records per episode is \MemRetrievedPerEp{}. Direct
offline counterfactual auditing yields $\Delta=\MemDelta{}$ (CI \MemDeltaCI{}), while
the shuffled control yields \MemShuffleDelta{} and \RTMemoryShuffled{}\%
success. Retrieval alignment alone reaches \RTMemoryRetrievalOnly{}\%,
generation bias alone \RTMemoryGenerationOnly{}\%, and both paths reach
\RTMemoryFull{}\% versus \RTMemoryOff{}\% memory-off. The comparison between
the sequential-protocol result and its references is shown in
Figure~\ref{fig:memgain}.

\section{Benchmarks and Protocols}
\label{app:protocols}

\paragraph{Memory-on comparisons outside RoboTwin.}
For LIBERO-10, CALVIN, and ManiSkill3, the memory-on row in main
Table~1 uses the same episode or chain list, candidate budget, and fixed
evaluation order as its memory-off counterpart. The store starts empty,
updates only from self-assessed outcomes, and is reset at task boundaries.
RoboTwin uses a separate 1{,}000-episode sequential study, matched
against its \RTMemoryOff{}\% memory-off baseline. The critic-only study
uses 200 paired episodes.

\subsection{RoboTwin~2.0 (Rep10)}

Ten representative bimanual tasks, official \ChunkSteps{}-step action
chunks, and official success checkers. The evaluation base is
10 tasks $\times$ 20 seeds $=$ 200 episodes per arm.
Each candidate set contains the default anchor and
$M=K{-}1$ independently seeded stochastic challengers from the base flow policy
under the progress-conditioned prompt (Appendix~\ref{app:pgprompt});
the measured mean number of decision points per episode is
\RTDecisionsPerEp{}. We report suite-level aggregates.

\paragraph{Two execution paths and the constant-anchor control.} The
greedy baseline runs the benchmark's direct rollout path; all
selection arms run a closed-loop path that pauses at each decision,
forms $K$ total candidates (one saved anchor plus $M{=}K{-}1$
stochastic draws), and executes the selected one. The two paths
are not automatically equivalent, so a constant-anchor
control---the full loop with the selector pinned to candidate 0---is
run to price the loop itself. It matches the direct greedy path
at the reported aggregate (\RTAnchorPass{}\% vs.\ \RTConfirmBase{}\%, both \RTConfirmBaseCount{}),
supporting execution transparency at suite resolution.

\subsection{LIBERO-10}

All 10 long-horizon tasks of the LIBERO-Long suite $\times$ 20
episodes, official success checkers, and the same policy checkpoint. The main
table reports the suite aggregate.

\subsection{CALVIN (ABC$\rightarrow$D)}

Official chain protocol on scene D: each chain is a sequence of five
language-conditioned subtasks; a chain scores $k$ if the first $k$
subtasks are completed consecutively. We report the average chain
length (mean $k$ over \CalvinChains{} chains) and Len-5 (fraction of
chains completing all five). All measured CALVIN values pass through the official
evaluation loop (Appendix~\ref{app:negative} documents why this clause
is essential). The privileged-diagnostic cell uses a 50-chain
budget due to cost.

\paragraph{Method arms.} The acceptance$+$recovery arms use
the same candidate protocol as RoboTwin~2.0. The conformal margin $\tau$ is calibrated on held-out offline counterfactual evaluations from
training scenes A/B/C (scene-disjoint ABC$\rightarrow$D protocol; we do not
describe this as task-disjoint when task semantics recur across scenes). The
admission thresholds and audited feature path remain fixed throughout scene-D
evaluation. Both random-of-$K$ and verdict-routing arms use the same \CalvinChains{} paired official chains.

\subsection{ManiSkill3 (PutOnPlateInScene25Main)}

The PutOnPlateInScene25Main task, simulated in
ManiSkill3~\citep{tao2024maniskill3} and used by RLinf-VLA~\citep{rlinf2025},
evaluates plate-placement success. Two base policies are tested:
the SFT checkpoint and the RL-finetuned checkpoint~\citep{rlinf2025}.
$K=\KCand{}$ candidates are formed at each decision (one anchor plus
$M=K{-}1$ stochastic challengers), identical to the RoboTwin~2.0
candidate protocol. The scalar factorial cells read only the rank score;
the four-way cells expose the full verdict. Thus ``scalar'' and ``four-way''
denote two inference interfaces of \PassCritic{}.

\paragraph{Episode budgets.}
Episode budgets follow the main paper, and the RL comparison uses 200 paired
episodes across five seed blocks. The RL random-of-$K$ control (\MSRlRandom{}\%,
\MSRlRandomCount{}) uses the same 200 paired episodes. A separate
25-episode SFT random-of-$K$ block (15/25 base vs.\ 19/25 random) is
reported only as a support diagnostic. Its higher random-of-$K$ rate reflects a
slice where anchor and challenger quality are closer. On the matched RL-FT
200-episode slice, the method reaches \MSRlMethod{}\% versus \MSRlRandom{}\% for random-of-$K$. Official success checkers are used throughout. Test-time
\texttt{env\_probe\_disabled=1} is verified for all deployable arms.

\paragraph{Paired uncertainty.}
SFT, 95\% CI $\MSSftPairedCI{}$, $p=\MSSftPairedP{}$; RL-FT, 95\% CI
$\MSRlPairedCI{}$, $p=\MSRlPairedP{}$. Both paired base-to-method comparisons have $p<0.05$.

\subsection{ManiSkill3 factorial}

ManiSkill3-SFT repeats the RoboTwin
factorial design; Table~\ref{tab:ms-factorial} reports the resulting
ManiSkill3-SFT cells. Ungated selection falls below the
anchor for both outputs. Gating moves the scalar output from
\MSSFScalarUngated{}\% to \MSSFScalarGated{}\%, near the \MSSftBase{}\% anchor,
and the four-way output from \MSSFTypedUngated{}\% to \MSSFTypedGated{}\%. Consequently, the four-way--scalar contrast grows from 1 point without gating to 7 points
with gating, giving a \MSSFFactorialInteraction{} pp interaction (95\% CI \MSSFFactorialInteractionCI; $p{=}\MSSFFactorialInteractionP$). This is
the same positive interaction pattern as RoboTwin; the CI excludes zero
($[+1.8,\,+10.6]$), and we report it as supporting evidence at a
different base policy. The separate acceptance$+$recovery arm reaches
\MSSftMethod{}\%, one point above the acceptance-only four-way cell.

\begin{table}[!ht]
\centering
\small
\setlength{\tabcolsep}{6pt}
\begin{tabular*}{\columnwidth}{@{\extracolsep{\fill}}lcc@{}}
\toprule
Critic output & Ungated & Anchor-gated \\
\midrule
Scalar quality & \MSSFScalarUngated{}\% & \MSSFScalarGated{}\% \\
Four-way verdict & \MSSFTypedUngated{}\% & \best{\MSSFTypedGated{}}\% \\
\bottomrule
\end{tabular*}
\caption{ManiSkill3-SFT $2\!\times\!2$ factorial.
All cells use the same paired episodes, candidates, seeds, and
\PassCritic{} checkpoint. Scalar versus four-way changes only the exposed
output; ungated versus anchor-gated changes only the intervention rule.
Recovery and memory are off. The policy anchor reaches \MSSftBase{}\%, and the
method with gating and recovery reaches \MSSftMethod{}\%. The interaction is
$\Delta_{\rm int}{=}\MSSFFactorialInteraction{}$\,pp (95\% paired bootstrap CI
\MSSFFactorialInteractionCI, paired sign-flip $p{=}\MSSFFactorialInteractionP$).}
\label{tab:ms-factorial}
\end{table}

\subsection{Budgets and Pairing}

\begin{table}[!ht]
\centering
\small
\setlength{\tabcolsep}{2.5pt}
\begin{tabularx}{\columnwidth}{@{}>{\raggedright\arraybackslash\hsize=1.108\hsize}X>{\raggedright\arraybackslash\hsize=1.270\hsize}X>{\raggedright\arraybackslash\hsize=0.784\hsize}X>{\raggedright\arraybackslash\hsize=0.838\hsize}X@{}}
\toprule
Benchmark & Protocol & Eps/arm & Pairing \\
\midrule
RoboTwin factorial & Rep10, \RTConfirmN{} paired eps & 200 & by seed \\
LIBERO-10 & 10 tasks $\times$ 20 eps & 200 & by episode \\
CALVIN deployable arms & official ABC$\rightarrow$D & \CalvinChains{} chains & paired by chain \\
CALVIN best-of-$K$ diagnostic & environment probing & 50 chains & support diagnostic \\
ManiSkill3 SFT & Plate task, $K{=}\KCand{}$ & 200 & by seed \\
ManiSkill3 RL-FT & Plate task, $K{=}\KCand{}$ & 200 & by seed \\
\bottomrule
\end{tabularx}
\caption{Episode budgets. Deployable arms within each paired comparison use identical task, seed,
checker, and episode plans. Privileged diagnostic controls
use separately declared budgets. Memory, where
enabled, persists only within an arm.}
\label{tab:budgets}
\end{table}

Table~\ref{tab:budgets} summarizes budgets. Pilot runs of at most 5
episodes were used for smoke-testing configurations and are excluded
from every reported number (Appendix~\ref{app:ledger}).

\section{Evaluation Protocol}
\label{app:ledger}

All reported \PassCritic{} experiments use the same checkpoint. The scalar and four-way conditions expose different interfaces of the same critic. Configurations
record the critic checkpoint together with the base-policy checkpoint,
gates, seeds, budgets, and selector. Smoke tests are capped at 5
episodes and excluded from all statistics. Seeds run in fixed order
with results logged as-completed. Free parameters of baselines (e.g.\
mean vs.\ median aggregation for the chunk ensemble) are determined before
launch.

\section{Evaluation Integrity Checks}
\label{app:leakage}

\subsection{Deployment Inputs}

The deployed controller uses RGB observations, policy candidates, critic
outputs, and memory records produced within the same run. The following
checks define the evaluation configuration:

\begin{itemize}\setlength\itemsep{1pt}
\item Deployment configurations disable environment probing.
\item Each memory index contains records from earlier episodes of the
      same task and experimental arm.
\item Memory outcomes come from the progress estimator and critic.
\item Paired arms share checkpoints, seeds, checkers, horizons, and
      episode budgets.
\end{itemize}

\subsection{Integrity Checks}

Table~\ref{tab:leakage} summarizes the checks applied to training,
features, memory, calibration, and paired evaluation.

\begin{table}[!ht]
\centering
\small
\setlength{\tabcolsep}{2.5pt}
\begin{tabularx}{\columnwidth}{@{}>{\raggedright\arraybackslash\hsize=0.801\hsize}X>{\raggedright\arraybackslash\hsize=1.006\hsize}X>{\raggedright\arraybackslash\hsize=1.193\hsize}X@{}}
\toprule
Issue & Symptom & Check \\
\midrule
Critic split & inflated held-out metrics & task-level training/evaluation split \\
Feature timing & post-action information in critic input & recompute features from pre-action buffers \\
Environment probing & privileged online information & disable probing in deployed configs \\
Memory source & environment-labeled records & audit record producers and fields \\
Calibration split & thresholds tuned on evaluation episodes & calibrate on held-out training-task groups \\
Protocol asymmetry & arms use different budgets or seeds & shared configuration and paired seeds \\
\bottomrule
\end{tabularx}
\caption{Evaluation integrity checks.}
\label{tab:leakage}
\end{table}

\subsection{Feature-Timing Check}

We recompute each critic feature from the pre-action buffers and compare
it with the stored feature vector. This check excludes rollout fields
such as achieved displacement. The final task-disjoint critic reaches
\OffVtwoBlind{}\% top-1 accuracy on the hard slice.

\subsection{Deployment-Parity Checks}

The final evaluation applies the following checks:
\begin{enumerate}\setlength\itemsep{1pt}
\item recompute critic features from pre-action buffers;
\item verify the deployed configuration disables environment probing;
\item verify the sources and fields of memory records;
\item check training, calibration, and evaluation splits;
\item match seeds, budgets, checkers, and checkpoints across paired arms;
\item reproduce the base checkpoint through the official evaluation loop.
\end{enumerate}

\section{CALVIN Integration Validation}
\label{app:calvin}

We use CALVIN's official evaluation loop. A preflight run reproduced the
base checkpoint at \CalvinBaseChain{} average chain length over
\CalvinChains{} chains. The greedy baseline, Random-of-$K$ control,
gate-and-recovery controller, regression audit, and privileged diagnostic
all use the same observation adapter, action adapter, chunking, and
checker.

\section{Baseline Implementations and Comparison Scope}
\label{app:baselines}

\subsection{Benchmark Results Summary}

The table below collects our measured results across all benchmarks. The factorial and operating-range results appear in the main paper; this table provides the full ladder for each benchmark under our protocol.

\begin{table*}[!tp]
\centering
\small
\setlength{\tabcolsep}{4pt}
\begin{tabular*}{\textwidth}{@{\extracolsep{\fill}}llll@{}}
\toprule
Benchmark & Method & Test-time selection & Result \\
\midrule
\multirow{7}{*}{RoboTwin SR (\%)} & \PolicyName{} greedy & none ($K{=}1$), paired & \RTConfirmBase{} \\
 & Random-of-$K$ & random & \RTRandomK{} \\
 & \PassCritic{} + \CalAcc{} & gated semantic rank & \RTTypedGated{} \\
 & \PassCritic{} + \CalAcc{} + recovery & routed recovery & \RTGateRecovery{} \\
 & Privileged diagnostic & environment probing & \RTConfirmOracle{} \\
 & Memory off & 1{,}000 sequential & \RTMemoryOff{} \\
 & \PassCritic{} + \DualMem{} & 1{,}000 sequential & \best{\RTMemoryFull{}} \\
\midrule
\multirow{5}{*}{LIBERO-10 SR (\%)} & \PolicyName{} greedy & none ($K{=}1$) & \LTenBase{} \\
 & Random-of-$K$ & random & \LTenRandomK{} \\
 & \PassCritic{} + \CalAcc{} + recovery & routed recovery & \best{\LTenCritic{}} \\
 & \PassCritic{} + \DualMem{} & matched order and budget & \best{\LTenDualMem{}} \\
 & Privileged diagnostic & environment probing & \LTenOracle{} \\
\midrule
\multirow{5}{*}{CALVIN avg. len.} & \PolicyName{} greedy & none ($K{=}1$) & \CalvinBaseChain{} (\CalvinLenFive{}) \\
 & Random-of-$K$ & random & \CalvinRandomK{} \\
 & \PassCritic{} + \CalAcc{} + recovery & routed recovery & \best{\CalvinCritic{} (\CalvinCriticLenFive{})} \\
 & \PassCritic{} + \DualMem{} & matched order and budget & \best{\CalvinDualMem{} (\CalvinDualMemLenFive{})} \\
 & Privileged diagnostic (50 chains) & environment probing & \CalvinOracleFifty{} \\
\midrule
\multirow{7}{*}{ManiSkill3 SR (\%)} & \PolicyName{}-SFT greedy & none ($K{=}1$) & \MSSftBase{} \\
 & SFT + \PassCritic{} + recovery & routed recovery & \best{\MSSftMethod{}} \\
 & SFT + \PassCritic{} + \DualMem{} & matched order and budget & \best{\MSSftDualMem{}} \\
 & RL-FT greedy & none ($K{=}1$) & \MSRlBase{} \\
 & RL-FT Random-of-$K$ & random & \MSRlRandom{} \\
 & RL-FT + \PassCritic{} + recovery & routed recovery & \best{\MSRlMethod{}} \\
 & RL-FT + \PassCritic{} + \DualMem{} & matched order and budget & \best{\MSRlDualMem{}} \\
\bottomrule
\end{tabular*}
\caption{Benchmark results. All rows use the same \PolicyName{} checkpoint within each benchmark. Thresholds are calibrated on held-out data. Task-blind benchmarks use task-disjoint splits, and CALVIN uses the scene-disjoint ABC$\rightarrow$D protocol.}
\label{tab:pilot-ladder}
\end{table*}

\subsection{Local Reproductions}

\begin{table*}[!tp]
\centering
\small
\setlength{\tabcolsep}{2pt}
\begin{tabularx}{\textwidth}{@{}>{\raggedright\arraybackslash\hsize=0.903\hsize}X>{\raggedright\arraybackslash\hsize=1.174\hsize}X>{\raggedright\arraybackslash\hsize=1.039\hsize}X>{\raggedright\arraybackslash\hsize=0.948\hsize}X>{\raggedright\arraybackslash\hsize=1.852\hsize}X>{\raggedright\arraybackslash\hsize=0.542\hsize}X>{\raggedright\arraybackslash\hsize=0.542\hsize}X@{}}
\toprule
Benchmark & Method & Code status & Protocol & Result & $\Delta$ & $p$ \\
\midrule
\multirow{4}{2.0cm}{RoboTwin~2.0 Rep10 SR (\%)}
 & \PolicyName{} candidate 0 & base checkpoint & $K{=}8$, 200 cells & \CmpRTBase{} (\CmpRTBaseCount{}) & --- & --- \\
 & V-GPS softmax~\citep{nakamoto2024vgps} & local $Q$; official rule & $T{=}1$, same 200 & \CmpRTVGPSSoftmax{} (\CmpRTVGPSSoftmaxCount{}) & \CmpRTVGPSSoftmaxDelta & \CmpRTVGPSSoftmaxMcNemarP \\
 & V-GPS + anchor~\citep{nakamoto2024vgps} & local $Q$; anchored & $K{=}8$, same 200 & \CmpRTVGPSAnchor{} (\CmpRTVGPSAnchorCount{}) & \CmpRTVGPSAnchorDelta & \CmpRTVGPSAnchorMcNemarP \\
 & VLA-ATTC RAC~\citep{li2026vlaattc} & local round-robin repr. & $K{=}8$, same 200 & \CmpRTRAC{} (\CmpRTRACCount{}) & \CmpRTRACDelta & \CmpRTRACMcNemarP \\
\midrule
\multirow{4}{2.0cm}{CALVIN ABC$\rightarrow$D average length}
 & \PolicyName{} candidate 0 & base checkpoint & $K{=}8$, \CalvinChains{} chains & \CmpCalvinBase{} & --- & --- \\
 & V-GPS softmax~\citep{nakamoto2024vgps} & local $Q$; official rule & $T{=}1$, same & \CmpCalvinVGPSSoftmax{} & \CmpCalvinVGPSSoftmaxDelta & $<$\CmpCalvinVGPSSoftmaxSignFlipP \\
 & V-GPS + anchor~\citep{nakamoto2024vgps} & local $Q$; anchored & $K{=}8$, same & \CmpCalvinVGPSAnchor{} & \CmpCalvinVGPSAnchorDelta & $<$\CmpCalvinVGPSAnchorSignFlipP \\
 & VLA-ATTC RAC~\citep{li2026vlaattc} & local round-robin repr. & $K{=}8$, same & \CmpCalvinRAC{} & \CmpCalvinRACDelta & $<$\CmpCalvinRACSignFlipP \\
\bottomrule
\end{tabularx}
\caption{Methods re-evaluated on the same benchmarks with \PolicyName{}.
All rows are local reproductions with method-specific training and calibration.
V-GPS uses a locally trained $Q$: one arm samples by
$\operatorname{softmax}(Q/T)$ at $T{=}1$ with keyed RNG, and the second adds
a validation-calibrated anchor threshold. RAC replaces the original
single-elimination tournament with all-pair round robin and a validation-calibrated anchor.
All rows use $K{=}8$, identical checkers, and \RTConfirmN{} paired Rep10 cells
or \CalvinChains{} official CALVIN ABC$\rightarrow$D chains. Validation-calibrated thresholds are fixed before evaluation and use no evaluation-task success outcomes.
$\Delta$ is in percentage points for RoboTwin and in average chain length for CALVIN.}
\label{tab:frozen-comparison}
\end{table*}

\paragraph{Direct comparison.}
Table~\ref{tab:frozen-comparison} uses the main evaluation's
episode/chain counts (\RTConfirmN{} paired RoboTwin cells, \CalvinChains{}
CALVIN chains). On RoboTwin, the anchor arm is
\CmpRTVGPSAnchorDelta{} points above the paired base (paired $p{=}\CmpRTVGPSAnchorMcNemarP$),
RAC is \CmpRTRACDelta{} points above (paired $p{=}\CmpRTRACMcNemarP$), and unconstrained softmax is \CmpRTVGPSSoftmaxDelta{} points below (paired $p{=}\CmpRTVGPSSoftmaxMcNemarP$). The anchor and RAC gains are significant, while the softmax change is not.  On \CalvinChains{} CALVIN
chains, softmax gains $\CmpCalvinVGPSSoftmaxDelta$ average length (paired
bootstrap 95\% CI $\CmpCalvinVGPSSoftmaxDeltaCI$, exact sign-flip
$p{<}\CmpCalvinVGPSSoftmaxSignFlipP$), the anchor arm gains
$\CmpCalvinVGPSAnchorDelta$ (CI $\CmpCalvinVGPSAnchorDeltaCI$,
$p{<}\CmpCalvinVGPSAnchorSignFlipP$), and RAC gains $\CmpCalvinRACDelta$
(CI $\CmpCalvinRACDeltaCI$, $p{<}\CmpCalvinRACSignFlipP$).
These results describe the local cross-domain reproduction setting.

\subsection{Component Matrix}

\begin{table*}[!t]
\centering
\small
\setlength{\tabcolsep}{4pt}
\begin{tabular*}{\textwidth}{@{\extracolsep{\fill}}lcccccc@{}}
\toprule
Arm & Prompt & $K$ & Selection rule & Critic output & Acceptance & Memory \\
\midrule
Scalar, ungated & progress-cond. & \KCand{} & scalar argmax & scalar & $\times$ & $\times$ \\
Scalar, anchor-gated & progress-cond. & \KCand{} & calibrated override & scalar & \checkmark & $\times$ \\
Four-way, ungated & progress-cond. & \KCand{} & verdict admission + rank & four-way & $\times$ & $\times$ \\
Typed, anchor-gated & progress-cond. & \KCand{} & calibrated override & four-way & \checkmark & $\times$ \\
\bottomrule
\end{tabular*}
\caption{Matched $2\!\times\!2$ component matrix. All four cells share the
identical sampling pipeline (critic checkpoint, progress-conditioned prompt,
one default anchor plus $M=K{-}1$ stochastic challengers, chunk length,
seeds, checkers, budgets);
only representation and intervention mode differ. Recovery and memory are off.}
\label{tab:matrix}
\end{table*}

Table~\ref{tab:matrix} is a literal factorial: the representation main effect,
gate main effect, and interaction are all estimable. Verdict collapse and recovery routing are evaluated afterward on the same 200 pairs, while the RoboTwin memory study
uses a distinct 1{,}000-episode sequential protocol.

\begin{table*}[!t]
\centering
\small
\setlength{\tabcolsep}{4pt}
\begin{tabular*}{\textwidth}{@{\extracolsep{\fill}}lcccc@{}}
\toprule
Configuration & Acceptance & Recovery & Memory \\
\midrule
Factorial (all 4 cells, Table~\ref{tab:matrix}) & on/off & $\times$ & $\times$ \\
\midrule
RoboTwin output ablation, no recovery
\quad (first five rows of main Table 2)            & \checkmark & $\times$ & $\times$ \\
RoboTwin recovery comparison
\quad (last two rows of main Table 2)              & \checkmark & \checkmark & $\times$ \\
Cross-benchmark critic-only row (main Table 1)     & \checkmark & \checkmark & $\times$ \\
Cross-benchmark full row (main Table 1)            & \checkmark & \checkmark & \checkmark \\
\midrule
RoboTwin memory study (1{,}000 sequential episodes) & \checkmark & \checkmark & on/off \\
\bottomrule
\end{tabular*}
\caption{Deployment component breakdown by benchmark. The factorial and
the first five output-ablation rows of main Table 2 use the gate-only
configuration with recovery off (Table~\ref{tab:matrix}).  The final two rows
of main Table 2 evaluate bounded recovery. Main Table 1 reports both the
critic-only controller and the full controller with memory. RoboTwin memory
uses its separate 1{,}000-episode sequential protocol.}
\label{tab:components}
\end{table*}

\subsection{Baseline Specifications}

\begin{description}\setlength\itemsep{2pt}
\item[Random-of-$K$.] Uniform choice among the
$K{=}\KCand{}$ candidates with an episode-seeded RNG. The same critic
computation is retained for latency matching.
\item[Scalar output + calibrated acceptance (\RTScalarGated{}\%).] The scalar cell reads
only the rank score as a single quality value, whereas the four-way cell reads
the full four-way verdict. The candidate sets and paired episodes are identical.
Recovery and memory are off in both cells.
The scalar gate threshold is independently calibrated from scalar harm scores using
Algorithm~\ref{alg:harm-calibration} and the same $\alpha$.
\item[Constant-anchor control (\RTAnchorPass{}\%).] The closed
selection loop with the selector pinned to candidate 0; gate, recovery,
and memory off. This is the in-loop reference for every selection arm.
\item[Override-only gate.] A rejected override executes the anchor
directly, with recovery disabled. This control measures candidate
substitution separately from bounded recovery.
\item[CALVIN random-of-$K$ (\CalvinRandomK{}).] Same candidate sampling inside the official chain loop, uniform-random selection seeded by (chain, decision) indices, all other switches off. The same \CalvinChains{} chains are paired with the four-way arm. Verdict routing
improves average chain length from \CalvinRandomK{} to
\CalvinCritic{} ($\Delta{=}\CalvinConfirmDelta$,
$p{=}\CalvinConfirmP$, 95\% CI \CalvinConfirmCI{}), with the gain
concentrated at deep completion.
\end{description}

\subsection{Fairness Statement}

All reproduced baselines consume the same candidate-set plan
(identical sampling seeds), episode budgets, checkers, and base-policy checkpoint
declared for the method arms. All arms share the same evaluation configuration.
No baseline was tuned on evaluation episodes, and validation-calibrated
thresholds are fixed before evaluation.

\subsection{Comparison Scope and Sources}
\label{app:numprov}

All values are produced by our evaluation harness under the declared protocol. Under matched-protocol local reproductions, V-GPS+anchor and RAC reach \CmpRTVGPSAnchor{}\% (\CmpRTVGPSAnchorDelta{}~pp over greedy) and \CmpRTRAC{}\% (\CmpRTRACDelta{}~pp over greedy), respectively. The full \PassCritic{} controller reaches \RTGateRecovery{}\%, exceeding them by 6.0~pp and 6.5~pp. All $p$-values follow the paired testing procedures defined in Appendix~\ref{app:repro}. Derived quantities include the
\HarnessErrorFactor$\times$ harness discrepancy
(\CalvinBaseSubtask{}/\CalvinLegacyHarness{}, both ours).

\subsection{CALVIN Results}

The official-loop baseline reaches \CalvinBaseChain{} average chain length
(\CalvinLenFive{}\% Len-5). In the equal-budget paired control,
random-of-$K$ reaches \CalvinRandomK{} and \PassCritic{} reaches
\CalvinCritic{} over \CalvinChains{} chains
($p{=}\CalvinConfirmP$). Typed routing provides a modest but significant
improvement over random selection. The 50-chain privileged diagnostic reaches
\CalvinOracleFifty{}~\CalvinOracleFiftyCI{}.

\begin{table}[!ht]
\centering
\small
\setlength{\tabcolsep}{3pt}
\begin{tabular*}{\columnwidth}{@{\extracolsep{\fill}}lcccc@{}}
\toprule
Depth & Typed & Random & Gap (pp) & Random count \\
\midrule
Len-1 & \CalvinTypedLenOne{}\% & \CalvinRandomKLenOne{}\% & \CalvinGapLenOne{} & 1{,}092 \\
Len-2 & \CalvinTypedLenTwo{}\% & \CalvinRandomKLenTwo{}\% & \CalvinGapLenTwo{} & 1{,}008 \\
Len-3 & \CalvinTypedLenThree{}\% & \CalvinRandomKLenThree{}\% & \CalvinGapLenThree{} & 912 \\
Len-4 & \CalvinTypedLenFour{}\% & \CalvinRandomKLenFour{}\% & \CalvinGapLenFour{} & \CalvinLenNPairedFour{} \\
Len-5 & \CalvinCriticLenFive{}\% & \CalvinRandomKLenFive{}\% & \CalvinGapLenFive{} & \CalvinLenNPairedFive{} \\
\bottomrule
\end{tabular*}
\caption{CALVIN completion depth breakdown. Rates are cumulative chain completion (\%)
at each depth for the \CalvinChains{} paired official chains. ``Random count'' is the number of chains
on which Random-of-$K$ completed at least $k$ subtasks out of 1{,}200; all depths share the full
1{,}200-chain paired set. The gap over random selection rises from Len-2 to
Len-4, and per-depth paired tests are significant at Len-3, Len-4, and Len-5
($p{<}0.01$). The main CALVIN comparison uses the average length of complete
chains.}
\label{tab:calvin-lenk}
\end{table}

\section{Paired Evidence and Statistical Tests}
\label{app:confirmledger}

\begin{table*}[!t]
\centering
\small
\begin{tabular*}{\textwidth}{@{\extracolsep{\fill}}lccc@{}}
\toprule
Comparison & Estimate / SR pair & 95\% CI & p-value \\
\midrule
Typed vs.\ scalar, anchor-gated & \RTScalarGated{}$\to$\RTTypedGated{} & \RTTypedGatedCI{} & \RTTypedGatedP \\
Output $\times$ gate interaction & $\RTFactorInteraction{}$ pp & \RTFactorInteractionCI{} & \RTFactorInteractionP \\
Four-way vs.\ binary phase & \RTBinaryPhase{}$\to$\RTTypedGated{} & --- & \RTFourVsBinaryP \\
Four-way vs.\ phase-off & \RTPhaseOff{}$\to$\RTTypedGated{} & --- & \RTFourVsPhaseOffP \\
Four-way vs.\ feasibility-off & \RTFeasOff{}$\to$\RTTypedGated{} & --- & \RTFourVsFeasOffP \\
Verdict-routed vs.\ blind recovery (200) & \RTBlindRecovery{}$\to$\RTRoutedRecovery{} & --- & \RTRoutedVsBlindRecoveryP \\
Verdict-routed vs.\ blind recovery (\RTRecovN{}) & \RTBlindRecoveryX{}$\to$\RTRoutedRecoveryX{} & --- & \RTRoutedVsBlindRecoveryXP \\
\quad states with no admitted candidate (\RTRecovStatesN{}) & \RTBlindStates{}$\to$\RTRoutedStates{} & --- & --- \\
\bottomrule
\end{tabular*}
\caption{Factorial and paired results within the four-way arm. Every row in this
table uses the same \RTConfirmN{} RoboTwin~2.0 episode pairs ($n=\RTConfirmN{}$),
except the last two rows, which use the \RTRecovN{} episodes and \RTRecovStatesN{}
states given in parentheses.
P-values follow the paired testing procedures defined in Appendix~\ref{app:repro}.}
\label{tab:confirmledger}
\end{table*}

\begin{table*}[!t]
\centering
\small
\begin{tabular*}{\textwidth}{@{\extracolsep{\fill}}lcl@{}}
\toprule
Test & Result & Reading \\
\midrule
Total critical-decision error UCB & $\varepsilon_{\rm total}\approx\OffVerdictErrUCB{}$ & one-sided 95\% Clopper--Pearson on 6/56 \\
Critical decisions & $m_L{=}\CriticalCountLower$, $m_U{=}\CriticalCountUpper$ & offline counterfactual count bounds \\
Conditional plug-in gain floor & \PropFiveLower{} pp & descriptive decomposition (\S\ref{app:descriptive}) \\
Per-task prediction vs. realization & $r_s{=}0.32$ / $r{=}0.55$ & $p{=}0.37$ / $p{=}0.10$, $n{=}\TaskCorrelationN{}$; descriptive consistency check \\
\bottomrule
\end{tabular*}
\caption{Critical-decision plug-in decomposition and consistency checks (\S\ref{app:descriptive}). The error
bound is a one-sided binomial bound on end-to-end task-blind
critical-decision errors, jointly counting verdict errors, admission
rejections, and conditional-ranking failures;
critical-count bounds are taken on $S\wedge\neg G$.}
\label{tab:predictconfirm}
\end{table*}

\paragraph{Factorial interpretation.} Under calibrated acceptance, the four-way verdict exceeds the scalar score
in the paired simple comparison. These simple effects yield a positive
$\RTFactorInteraction{}$-point difference-in-differences estimate (95\%~CI $\RTFactorInteractionCI{}$~pp).
Verdict-routed recovery reaches \RTRoutedRecovery{}\% compared with
\RTBlindRecovery{}\% for blind recovery on the 200-episode block. On the
extended set of \RTRecovN{} episodes, it reaches \RTRoutedRecoveryX{}\%
compared with \RTBlindRecoveryX{}\% ($p{=}\RTRoutedVsBlindRecoveryXP{}$).

\begin{table}[!ht]
\centering
\small
\setlength{\tabcolsep}{2pt}
\begin{tabular*}{\columnwidth}{@{\extracolsep{\fill}}lcc@{}}
\toprule
Configuration & SR (\%) & $N$ / set \\
\midrule
Frozen anchor (greedy) & \RTConfirmBase{} & 200, factorial \\
Scalar ungated & \RTScalarUngated{} & 200, factorial \\
Typed ungated & \RTTypedUngated{} & 200, factorial \\
Scalar gated & \RTScalarGated{} & 200, factorial \\
Typed gated & \textbf{\RTTypedGated{}} & 200, factorial \\
Typed gated $+$ verdict-routed recovery & \RTGateRecovery{} & 200, factorial \\
Privileged best-of-$K$ (diagnostic) & \RTConfirmOracle{} & 200, factorial \\
\midrule
Acceptance + recovery (mem off) & \RTMemoryOff{} & 1{,}000, sequential \\
Acceptance + recovery + \DualMem{} & \RTMemoryFull{} & 1{,}000, sequential \\
\bottomrule
\end{tabular*}
\caption{RoboTwin~2.0 success-rate reference. All rows use the same policy checkpoint. The factorial uses 200 seed-paired episodes; the memory study uses 1{,}000 sequential episodes (100 per task) because within-run retrieval requires accumulated history.}
\label{tab:rtnumbers}
\end{table}

The memory study runs 100 sequential episodes per task so that records
can accumulate within each task. \DualMem{} reaches \RTMemoryFull{}\% on
these 1{,}000 episodes. The 200-episode factorial and its
\RTConfirmOracle{}\% privileged diagnostic appear in a separate block.

\paragraph{Source of the privileged diagnostic.}
The privileged best-of-$K$ diagnostic is
\RTConfirmOracle{}\% (135/\RTConfirmN{}), evaluated on the same
\RTConfirmN{} paired candidate trees as the four factorial cells and
the greedy anchor. It is a privileged environment-probing diagnostic
that retrospectively selects the best candidate per decision from the
fixed candidate set and is excluded from all deployable-arm inference.
The finite-budget gap it estimates
($\hat h=\RTConfirmOracle{}-\RTConfirmBase{}=\RTSelectionHeadroom{}$ pp) measures proposal
headroom on the same candidate trees. Continuation inconsistency can
make this finite diagnostic fall below the self-consistent tree-oracle ceiling.
The LIBERO-10 privileged best-of-$K$ diagnostic is
\LTenOracle{}\% (198/200), evaluated on the same paired candidate trees
as the greedy and \PassCritic{} arms.

\begin{table}[!ht]
\centering
\small
\begin{tabular*}{\columnwidth}{@{\extracolsep{\fill}}lc@{}}
\toprule
Quantity / arm & Result \\
\midrule
$\mu_1$ (success-reaching) & \MemMuOne{} \MemMuOneCI{} \\
$\mu_0$ (non-success-reaching) & \MemMuZero{} \MemMuZeroCI{} \\
$\Delta=\mu_1-\mu_0$ & \MemDelta{} \MemDeltaCI{} \\
Shuffled-judgment $\Delta$ & \MemShuffleDelta{} \\
Memory off & \RTMemoryOff{}\% \\
Retrieval feature only & \RTMemoryRetrievalOnly{}\% \\
Generation bias only & \RTMemoryGenerationOnly{}\% \\
Both paths & \RTMemoryFull{}\% \\
Shuffled judgments & \RTMemoryShuffled{}\% \\
Both vs.\ off (exact McNemar $p$) & \RTMemoryMcNemarP{} \\
\bottomrule
\end{tabular*}
\caption{Memory mechanism study on RoboTwin~2.0 Rep10
(\RTMemoryN{} matched sequential episodes). Outcome comparisons and
self-judgment estimates use separate held-out records. Brackets are
95\% confidence intervals.}
\label{tab:memorymechanism}
\end{table}

\paragraph{Self-assessment audit.}
The $\mu_1$ rate (\MemMuOne{} agreement, \MemMuOneAgree{}) is high but not saturated:
\MemMuOneDisagree{} success-reaching records are self-judged negative (false negatives from
early progress-graph checkpoints that advance the current stage before the environment's success
criterion fires). Memory writes use the progress-graph output. The disagreement
shows the difference between this signal and environment success.

\paragraph{Shift diagnostic.} We compare calibration and deployment features
after whitening with calibration statistics. Per-benchmark MMD, classifier
two-sample AUC, and effective sample size are computed per benchmark;
the largest standardized MMD is \ShiftMaxMMD{}.

\paragraph{Gate regression.}
Proposition~1 covers the memory-off override channel on calibration
distribution $Q$. The realized paired regression rates are
RoboTwin~2.0 \RTRegressRate{}\%,
LIBERO-10 \LTenRegressRate{}\%, and CALVIN \CalvinRegressRate{}\%.

\paragraph{Recovery interpretation.} On the paired RoboTwin block,
verdict-routed recovery reaches \RTRoutedRecovery{}\% versus
\RTBlindRecovery{}\% for blind recovery, a +1.5-point routing contrast
($p=\RTRoutedVsBlindRecoveryP$). On the extended set of \RTRecovN{} episodes,
verdict-routed recovery improves success by \RTRoutedVsBlindRecoveryXDelta{} points
($p{=}\RTRoutedVsBlindRecoveryXP{}$), and by \RTRoutedStatesDelta{} points on
the \RTRecovStatesN{} states where no candidate passes semantic admission
(Table~\ref{tab:extra-selectors}). The deployed controller uses this route when
semantic admission is empty.

\paragraph{CALVIN comparison.} The routing test is defined on paired
per-chain average-length differences over complete five-subtask chains; no
position-wise test is used for the headline comparison.

\paragraph{Budget and threshold sweeps.} On the same \RTConfirmN{} paired
episodes, verdict-based selection under calibrated acceptance reaches
\RTConfirmKtwo{}/\RTConfirmKfour{}/\RTTypedGated{}/\RTKsSixteen{}\% at
$K{=}2/4/8/16$ (Table~\ref{tab:ksweep}). Sweeping the
margin threshold from a permissive to a conservative setting moves success
from \ThreshSuccessLow{}\% through \ThreshSuccessSelect{}\% (selected) to
\ThreshSuccessHigh{}\%: a stable operating neighborhood of at most
4.5\,pp around the calibrated value.

\begin{table}[!ht]
\centering
\small
\setlength{\tabcolsep}{10pt}
\begin{tabular*}{\columnwidth}{@{\extracolsep{\fill}}lc@{}}
\toprule
Candidate budget & SR (\%) \\
\midrule
$K{=}2$ & \RTConfirmKtwo{} \\
$K{=}4$ & \RTConfirmKfour{} \\
$K{=}8$ (default) & \RTTypedGated{} \\
$K{=}16$ & \RTKsSixteen{} \\
\midrule
Best-of-$K$ oracle ($K{=}8$, privileged) & \RTConfirmOracle{} \\
\bottomrule
\end{tabular*}
\caption{Candidate-budget sweep on RoboTwin~2.0. Typed selection under calibrated acceptance (without recovery) on the same \RTConfirmN{} paired episodes; only $K$ changes. Success saturates concavely toward, but well below, the privileged oracle.}
\label{tab:ksweep}
\end{table}

\section{Additional Experiments}
\label{app:additional}

This section reports additional experiments on RoboTwin~2.0. Unless stated
otherwise, all experiments use the frozen \PolicyName{} checkpoint with
$K{=}\KCand$ candidates, the official success checkers, and the paired
statistical procedures described in Appendix~\ref{app:repro}. The last
subsection collects clarifications of the main text.

\subsection{Comparison with Additional Selectors}

\begin{table}[!ht]
\centering
\small
\setlength{\tabcolsep}{3pt}
\begin{tabular*}{\columnwidth}{@{\extracolsep{\fill}}lccc@{}}
\toprule
Comparison & $N$ & Ours & Compared \\
\midrule
vs.\ greedy decoding & 200 & \RTGateRecovery{} & \RTConfirmBase{} \\
vs.\ SPR~\citep{dai2026spr} & 200 & \RTGateRecovery{} & \RTSPR{} \\
vs.\ RoVer~\citep{dai2025rover} & 200 & \RTGateRecovery{} & \RTRoVer{} \\
vs.\ MG-Select~\citep{jang2026mgselect} & 200 & \RTGateRecovery{} & \RTMGSelect{} \\
\midrule
vs.\ RoboMonkey & \XCmpN{} & \XCmpOurs{} & \XCmpRoboMonkey{} \\
vs.\ VLA-ATTC & \XCmpN{} & \XCmpOurs{} & \XCmpVLAATTC{} \\
\midrule
Routed vs.\ blind recovery & \RTRecovN{} & \RTRoutedRecoveryX{} & \RTBlindRecoveryX{} \\
\quad states with no admitted candidate & \RTRecovStatesN{} & \RTRoutedStates{} & \RTBlindStates{} \\
\midrule
RoboTwin-finetuned \PolicyName{} vs.\ greedy & \RTFtN{} & \RTFtMethod{} & \RTFtBase{} \\
\bottomrule
\end{tabular*}
\caption{Additional comparisons on RoboTwin~2.0. Success rates (\%) of \PassCritic{} and the compared method are reported over $N$ paired episodes, or over $N$ decision states for the states with no admitted candidate.}
\label{tab:extra-selectors}
\end{table}

We reproduce the contemporaneous SPR~\citep{dai2026spr}, RoVer~\citep{dai2025rover},
and MG-Select~\citep{jang2026mgselect} on the paired protocol of the main
paper, where the thresholds of each method are tuned on development seeds
that are disjoint from the test episodes. As shown in
Table~\ref{tab:extra-selectors}, \PassCritic{} outperforms the strongest of
them, MG-Select, by 6.5 points. On an extended set of \XCmpN{} paired
episodes, \PassCritic{} further improves success over RoboMonkey and
VLA-ATTC by 12.0 and 6.5 points, respectively. These methods compress each
candidate into a scalar or pairwise score, while \PassCritic{} identifies why a
candidate is unsuitable at the current phase and routes each verdict to a
different control response.

For recovery, we extend the paired comparison from 200 to \RTRecovN{}
episodes. Verdict-routed recovery improves success over blind resampling under
the same candidate budget by \RTRoutedVsBlindRecoveryXDelta{} points (exact
McNemar $p{=}\RTRoutedVsBlindRecoveryXP{}$), and the improvement increases to
\RTRoutedStatesDelta{} points on the \RTRecovStatesN{} states where no
candidate passes semantic admission. Moreover, \PassCritic{} improves a
\PolicyName{} checkpoint finetuned on RoboTwin from \RTFtBase{}\% to
\RTFtMethod{}\%, which, together with the SFT and RL-finetuned bases on
ManiSkill3 in Table~\ref{tab:main}, covers base policies with different
sampling distributions.

Among other related methods, BID~\citep{liu2025bid} and
MG-Select~\citep{jang2026mgselect} rank candidates by temporal coherence and
model confidence, respectively, and MemoryVLA~\citep{shi2026memoryvla} trains
a memory module into the policy. In contrast, \PassCritic{} adds
phase-grounded verdicts and experience reuse to a frozen policy. Methods that
change policy training, such as ReconVLA~\citep{song2026reconvla}, are
complementary and can serve as our base policy.

\subsection{Verification and Prompting}

\begin{table}[!ht]
\centering
\small
\setlength{\tabcolsep}{6pt}
\begin{tabular*}{\columnwidth}{@{\extracolsep{\fill}}lcc@{}}
\toprule
Policy prompt & Greedy & Four-way verdict \\
\midrule
Instruction only & \RTPromptGreedyInstr{} & \RTPromptVerdictInstr{} \\
$+$ progress prompt & \RTPromptGreedyProg{} & \best{\RTPromptVerdictProg{}} \\
\bottomrule
\end{tabular*}
\caption{Success rates (\%) of greedy decoding and the four-way verdict with and without the progress-conditioned prompt on RoboTwin~2.0. Recovery and memory are disabled, and the critic uses the predicted frontier in both rows.}
\label{tab:prompt-verify}
\end{table}

Table~\ref{tab:prompt-verify} crosses the policy prompt with the controller
over 200 paired episodes. With the instruction alone, the four-way verdict
improves greedy decoding from \RTPromptGreedyInstr{}\% to
\RTPromptVerdictInstr{}\%, which accounts for 11.0 of the 13.0-point gain. The
progress-conditioned prompt leaves greedy success unchanged, while it raises
the success of the four-way verdict by a further 2.0 points. This indicates
that phase-semantic verification provides most of the improvement, and the
prompt contributes by supplying the critic with better candidates.

\subsection{Latency}

\begin{table}[!ht]
\centering
\small
\setlength{\tabcolsep}{6pt}
\begin{tabular*}{\columnwidth}{@{\extracolsep{\fill}}lr@{}}
\toprule
Component & Time (ms) \\
\midrule
\PolicyName{} decision (greedy) & \LatGreedy{} \\
7 extra candidates (batched) & $+$\LatCand{} \\
Candidate featurization & $+$\LatFeat{} \\
Progress estimation & $+$\LatProg{} \\
Critic & $+$\LatCritic{} \\
Memory retrieval and writing & $+$\LatMem{} \\
Recovery (amortized) & $+$\LatRecov{} \\
\midrule
Our system & \LatTotal{} \\
\midrule
Additional time per task (s) & $+$\LatTaskExtra{} \\
Mean jerk, ours\,/\,\PolicyName{} & \JerkOurs{}\,/\,\JerkBase{} \\
\bottomrule
\end{tabular*}
\caption{Per-decision latency of our system on one L40S GPU, together with its effect on task duration and motion smoothness.}
\label{tab:latency}
\end{table}

As shown in Table~\ref{tab:latency}, our system increases the per-decision
latency by \LatOverhead{}\,ms, where candidate featurization and progress
estimation account for most of the additional time. As with \PolicyName{}
alone, the robot waits for the next chunk after each execution, so the
additional time corresponds to \LatChunkFrac{}\% of a 2\,s chunk and extends a
complete task by \LatTaskExtra{}\,s. The mean jerk of the executed motion
remains close to that of \PolicyName{}, indicating that the selected chunks
preserve smooth motion.

\subsection{Robustness to Frontier and DAG Errors}

\begin{table}[!ht]
\centering
\small
\setlength{\tabcolsep}{2pt}
\begin{tabular*}{\columnwidth}{@{\extracolsep{\fill}}lcc@{}}
\toprule
Perturbation & Ours & W/o critic \\
\midrule
Predicted frontier & \RobPredOurs{} & \RobPredBase{} \\
\FrontierDeployErr{}\% wrong stages & \RobInjOurs{} & \RobInjBase{} \\
Stage lags by 1\,/\,2\,/\,3 & \RobTrailOurs{} & \RobTrailBase{} \\
Unseen tasks & \RobUnseen{} & --- \\
Two extra DAG nodes & \RobDAGExtra{} & --- \\
Adjacent DAG stages swapped & \RobDAGSwap{} & --- \\
\bottomrule
\end{tabular*}
\caption{Change in success rate (points) under frontier and DAG perturbations on RoboTwin~2.0, relative to the true frontier and the reference DAG. Wrong stages denote stage estimates set to a wrong stage, and unseen tasks use predicted stages.}
\label{tab:frontier-robust}
\end{table}

The estimated frontier deviates from the true one at
\FrontierDeployErr{}\% of deployed decisions and at
\FrontierHeldoutErr{}\% of held-out examples. These errors mainly shift
verdicts from \emph{Progressing} to \emph{Premature}, by
\FrontierShiftProg{} and \FrontierShiftPrem{} points of the verdict share,
respectively, so that \FrontierKeepAnchor{}\% of the affected decisions still
execute the \PolicyName{} action, and frontier errors are not associated with episode
failure (odds ratio \FrontierErrOR{}, 95\%~CI \FrontierErrORCI{}).
Table~\ref{tab:frontier-robust} reports the resulting change in success, where
the stage lag denotes an estimated stage that trails the true one. Setting
\FrontierDeployErr{}\% of stage estimates to a wrong stage reduces the success
of our system by 0.9 points, compared with 4.5 points for \PolicyName{} without
the critic, and the predicted stages on \RobUnseenTasks{} unseen tasks reduce
success by 1.1 points. For the DAG, adding two extra nodes and swapping
adjacent stages reduce success by 0.4 and 2.8 points, respectively. The
reference graphs used for validation are written from the official task
descriptions, and the reference view of the progress estimator is the first
frame after reset, where using the current frame instead changes success by
\RobRefViewCur{} points.

\subsection{Verdict Audit}

\begin{table}[!ht]
\centering
\small
\setlength{\tabcolsep}{8pt}
\begin{tabular*}{\columnwidth}{@{\extracolsep{\fill}}lcc@{}}
\toprule
Verdict & Precision & Recall \\
\midrule
\emph{Progressing} & \AuditProgP{} & \AuditProgR{} \\
\emph{Premature} & \AuditPremP{} & \AuditPremR{} \\
\emph{Redundant} & \AuditRedP{} & \AuditRedR{} \\
\emph{Infeasible} & \AuditInfP{} & \AuditInfR{} \\
\midrule
Overall accuracy & \multicolumn{2}{c}{\AuditAcc{}} \\
Expected calibration error & \multicolumn{2}{c}{\AuditECE{}} \\
\bottomrule
\end{tabular*}
\caption{Precision and recall (\%) of the four-way verdicts against labels derived from the simulator state.}
\label{tab:verdict-audit}
\end{table}

To examine whether the verdicts carry their intended semantics, we label
\AuditN{} deployed verdicts with the simulator state, which is unavailable to
the controller. As shown in Table~\ref{tab:verdict-audit}, the verdicts
achieve \AuditAcc{}\% accuracy with \AuditECE{}\% expected calibration error.
\emph{Progressing} and \emph{Redundant} reach a precision above 93\%, while
\emph{Premature} and \emph{Infeasible} remain above 82\%.

\subsection{\DualMem{} over Time}

\begin{figure}[!ht]
\centering
\includegraphics[width=0.92\columnwidth]{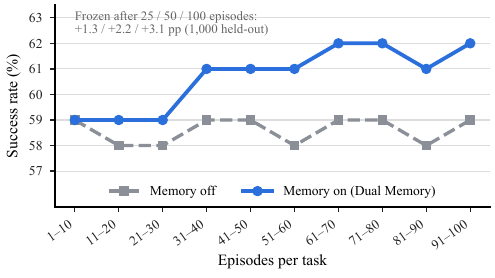}
\caption{Success rate of the memory-on and memory-off controllers during sequential deployment on RoboTwin~2.0. Each point averages 10 consecutive episodes of every task, and the inset reports the gains of memory frozen at different stages.}
\label{fig:memcurve}
\end{figure}

\begin{table*}[!t]
\centering
\small
\setlength{\tabcolsep}{5pt}
\begin{tabular*}{\textwidth}{@{\extracolsep{\fill}}lccccccccccc@{}}
\toprule
Episodes per task & 1--10 & 11--20 & 21--30 & 31--40 & 41--50 & 51--60 & 61--70 & 71--80 & 81--90 & 91--100 & Overall \\
\midrule
Memory off & 59 & 58 & 58 & 59 & 59 & 58 & 59 & 59 & 58 & 59 & \MemCurveOff{} \\
Memory on & 59 & 59 & 59 & 61 & 61 & 61 & 62 & 62 & 61 & 62 & \MemCurveOn{} \\
\bottomrule
\end{tabular*}
\caption{Success rate (\%) of the memory-on and memory-off controllers during sequential deployment on RoboTwin~2.0, in bins of 10 episodes per task.}
\label{tab:mem-bins}
\end{table*}

\begin{table}[!ht]
\centering
\small
\setlength{\tabcolsep}{3pt}
\begin{tabular*}{\columnwidth}{@{\extracolsep{\fill}}llc@{}}
\toprule
Setting & Reference & $\Delta$ (points) \\
\midrule
Frozen at 25\,/\,50\,/\,100 ep. & memory off & \MemFreezeTwentyFive{}\,/\,\MemFreezeFifty{}\,/\,\MemFreezeHundred{} \\
Non-phase retrieval & \DualMem{} & $-$\MemRtSGap{} \\
Stage lags by 1\,/\,2\,/\,3 & memory off & \MemTrailGain{} \\
True stages & memory off & \MemTrueStageGain{} \\
\bottomrule
\end{tabular*}
\caption{Additional \DualMem{} analyses on RoboTwin~2.0. Each entry is the change in success rate (points) relative to the stated reference.}
\label{tab:mem-extra}
\end{table}

\begin{table}[!ht]
\centering
\small
\setlength{\tabcolsep}{6pt}
\begin{tabular*}{\columnwidth}{@{\extracolsep{\fill}}llcc@{}}
\toprule
Critic & Test-time judgment & Memory off & Memory on \\
\midrule
Scalar critic & scalar score & \RTUniScalarOff{} & \RTUniScalarOn{} \\
\PassCritic{} & four-way verdict & \RTUniOursOff{} & \best{\RTUniOursOn{}} \\
\bottomrule
\end{tabular*}
\caption{Success rates (\%) of the scalar critic and \PassCritic{} with and without \DualMem{} on RoboTwin~2.0 under a unified protocol of \RTUniN{} paired episodes.}
\label{tab:unified}
\end{table}

Table~\ref{tab:mem-bins} and Figure~\ref{fig:memcurve} split a second sequential run of \RTMemoryN{}
episodes into bins of 10 episodes per task. Since every task starts from an
empty store, the two controllers achieve the same success in the first bin.
As experience accumulates, \DualMem{} raises success from 59\% to 62\%, with
most of the gain obtained within 60 episodes, and it matches or exceeds the
memory-off controller in every bin. The \RTMemoryDelta{}-point gain reported in
the main paper is therefore averaged over the accumulation period. To measure
the value of accumulated experience directly, we freeze the store after 25,
50, and 100 episodes per task and evaluate it on \MemFreezeN{} held-out
episodes. As shown in Table~\ref{tab:mem-extra}, the gain increases from 1.3
to 3.1 points and grows consistently across tasks. Replacing phase-aligned
retrieval with retrieval by visual similarity alone, similar to
Retrieve-then-Steer~\citep{zhao2026retrievethensteer}, reduces success by
\MemRtSGap{} points. \DualMem{} remains effective when the estimated stage lags
behind the true one, improving success by 1.2 to 1.9 points. Under a unified
protocol of \RTUniN{} paired episodes (Table~\ref{tab:unified}), memory
improves \PassCritic{} by 2.4 points and the scalar critic by 0.5 points,
suggesting that memory is most effective when it stores phase-semantic
judgments. \DualMem{} also improves all four benchmarks in
Table~\ref{tab:main}. Each task accumulates its own
experience, and retrieval across tasks is left for future work.

\subsection{Proposal Bound and Candidate Budget}
\label{app:bound}

Greedy decoding is \RTSelectionHeadroom{} points below the privileged
best-of-$K$ oracle with $K{=}\KCand$, and \PassCritic{} closes
\RTCriticGain{} points of this gap, compared with \RTBestBaselineGain{} points
for the strongest baseline in Table~\ref{tab:main}. In \RTNoSuccessCand{}\% of
episodes, none of the $K{=}\KCand$ candidates succeeds, which bounds the
performance of any selector, and selection errors account for the remaining
\RTSelectionMiss{} points. Recovery extends this bound, as its redrawn
candidates raise the oracle success from \RTConfirmOracle{}\% to
\RTOracleRecovery{}\%. With an average of \RTCandPerDecision{} candidates per
decision, \PassCritic{} achieves \RTGateRecovery{}\%, slightly above its $K{=}16$
result without recovery (\RTKsSixteen{}\%) in Table~\ref{tab:ksweep}, and outperforms blind
resampling under the same budget by \RTRoutedVsBlindRecoveryXDelta{} points.

\subsection{Clarifications of the Main Text}
\label{app:clarify}

This subsection collects clarifications of the main text requested during
review.

\paragraph{Deployment.} Throughout the paper, \emph{deployed} refers to
test-time verification of a validated and frozen checkpoint, which is distinct
from real-world deployment.

\paragraph{Progress frontier.} The task DAG is generated once per task by an
LLM (\DAGLLMModel{}) from the natural-language task instruction alone. The
reference view of the progress estimator $\Phi$ is the first frame after reset,
and $\Phi$ is trained on tasks disjoint from evaluation.

\paragraph{Decision rule with recovery.} Eq.~(\ref{eq:decision}) writes each
recovery round as a single step. In full, the executed chunk is
$a_t^{\rm exec}=\mathcal D(\mathcal A_t,0)$, where the decision operator
$\mathcal D$ is applied recursively over recovery rounds, as
\begin{equation}
\mathcal D(\mathcal A,b)=\begin{cases}
a^{(k^*)}, & \mathcal F{\ne}\emptyset,\ s_{k^*}{-}s_0{>}\widehat\tau,\\
\mathcal D\big(\{a^{(0)}\}{\cup}\,\mathcal C(\widehat v),\,b{+}1\big), & \mathcal F{=}\emptyset,\ b{<}B,\\
a^{(0)}, & \text{otherwise},
\end{cases}
\end{equation}
where $\mathcal F$, $k^*$, and $\widehat v$ are computed on the current
candidate set $\mathcal A$, $\mathcal C(\widehat v)$ denotes $K{-}1$
challengers redrawn under the instruction for verdict $\widehat v$, $s_0$
denotes the rank score of the saved anchor, and $b$ denotes the number of
recovery rounds already used, with $B{=}2$ in all experiments.

\paragraph{Memory retrieval.} Retrieval in Eq.~(\ref{eq:retrieval}) keeps the
four highest-scoring records of the frontier stage. Generation bias is the sole
pathway through which memory affects candidate generation.

\paragraph{Executed verdicts.} In Table~\ref{tab:verdicts}, executed chunks
with verdicts other than \emph{Progressing} correspond to anchor fallbacks or
recovery chunks.

\paragraph{Real-robot evidence.} The two real-robot cases in
Figure~\ref{fig:realrobot} serve as a preliminary feasibility check on
hardware and do not establish full real-world robustness. Cross-task retrieval
and systematic disturbance suites are left for future work.

\section{Statistical Procedures and Reproducibility}
\label{app:repro}

\begin{figure}[!t]
\centering
\includegraphics[width=\columnwidth]{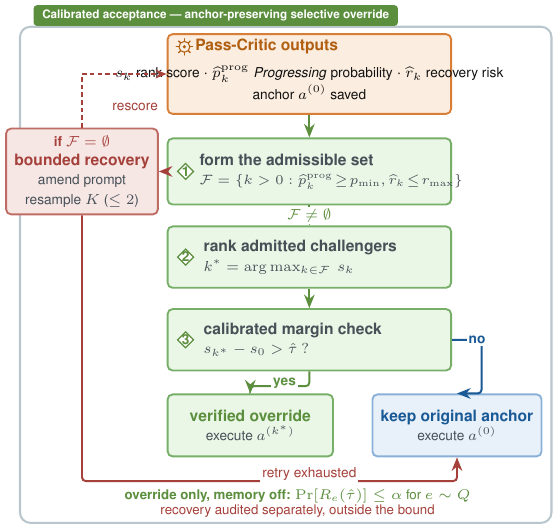}
\caption{Calibrated acceptance. Progress and recovery-risk
screens form the admissible set. The highest-ranked challenger replaces
the anchor when its margin exceeds $\hat\tau$. An empty set triggers
bounded recovery, and a failed margin test keeps the anchor.}
\label{fig:gate}
\end{figure}

\begin{figure*}[!t]
\centering
\begin{minipage}[t]{0.48\textwidth}
\centering
\includegraphics[width=\linewidth]{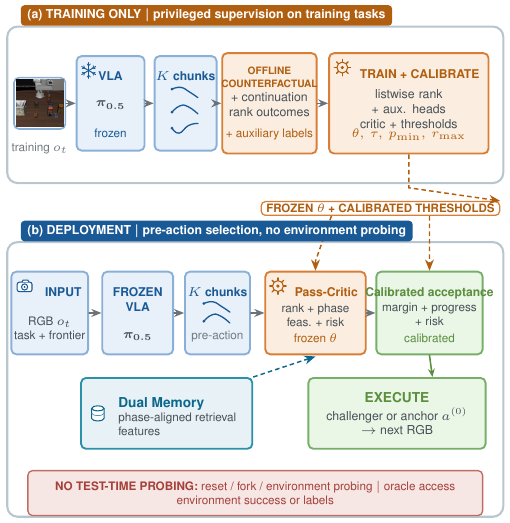}
\caption{Training and deployment data flow. (a)~Offline
counterfactual evaluation on training tasks creates ranking and auxiliary
targets for the critic and calibration data for the gate.
(b)~At deployment, the controller uses the current observation,
candidate chunks, critic outputs, and self-assessed memory.}
\label{fig:traindeploy}
\end{minipage}\hfill
\begin{minipage}[t]{0.48\textwidth}
\centering
\includegraphics[width=\linewidth]{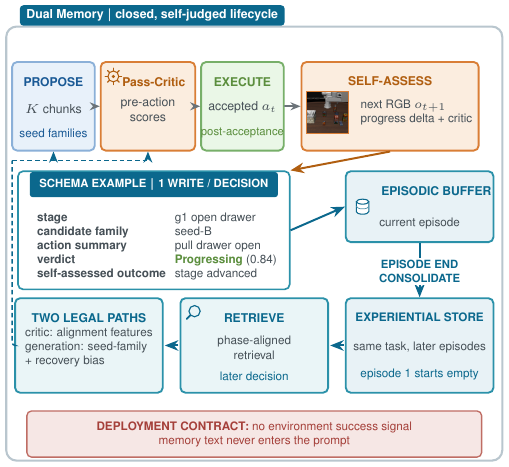}
\caption{\DualMem{} lifecycle. Each task starts with an empty
store. After each decision, the next observation provides a progress
change that is written to online memory. Episode-end consolidation moves
records to the per-task store. Later decisions retrieve stage-matched
records for the critic feature and candidate-family bias.}
\label{fig:memlife}
\end{minipage}
\end{figure*}

\begin{table*}[!t]
\centering
\small
\setlength{\tabcolsep}{2pt}
\begin{tabularx}{\textwidth}{@{}>{\raggedright\arraybackslash\hsize=1.483\hsize}X>{\raggedright\arraybackslash\hsize=1.066\hsize}X>{\raggedright\arraybackslash\hsize=0.649\hsize}X>{\raggedright\arraybackslash\hsize=0.649\hsize}X>{\raggedright\arraybackslash\hsize=0.649\hsize}X>{\raggedright\arraybackslash\hsize=0.556\hsize}X>{\raggedright\arraybackslash\hsize=1.947\hsize}X@{}}
\toprule
Method (base$\to$method SR\,\%) & Base-policy requirement & Runtime check & Guarantee & Memory & Neg.\ regimes & Output $\rightarrow$ control \\
\midrule
\multicolumn{7}{@{}l}{\emph{Test-time selection and verification methods}} \\
V-GPS (\CtxVGPSBase{}$\to$\CtxVGPSMethod{})~\citep{nakamoto2024vgps} & none & --- & --- & --- & --- & scalar $Q(s,a)$ $\rightarrow$ select \\
VLA-ATTC (\CtxVLAATTCBase{}$\to$\CtxVLAATTC{})~\citep{li2026vlaattc} & none & --- & --- & --- & --- & pairwise preference $\rightarrow$ select \\
Pre-VLA (\CtxPreVLABase{}$\to$\CtxPreVLA{})~\citep{sun2026prevla} & none & runtime & --- & --- & --- & safety $+$ advantage $\rightarrow$ filter / resample \\
\SysName{} (ours; \LTenBase{}$\to$\best{\LTenCritic{}}) & none & \checkmark & gate bound & self-judged & \checkmark & four verdicts $+$ rank $\rightarrow$ admit / defer / suppress / resample \\
\midrule
\multicolumn{7}{@{}l}{\emph{Benchmark-adapted or model-internal test-time systems}} \\
RoboMonkey (\CtxRoboMonkeyBase{}$\to$\CtxRoboMonkey{})~\citep{kwok2025robomonkey} & policy $+$ verifier FT & --- & --- & --- & --- & scalar reward $\rightarrow$ select \\
MPCoT (\CtxMPCoTBase{}$\to$\CtxMPCoT{})~\citep{mpcot2026} & latent reasoner trained & --- & --- & --- & --- & path scores $\rightarrow$ aggregate \\
Sentinel-VLA (\CtxSentinelBase{}$\to$\CtxSentinel{})~\citep{li2026sentinel} & staged $+$ online adapters & --- & --- & --- & --- & execution-status class $\rightarrow$ reason / recover \\
\midrule
\multicolumn{7}{@{}l}{\emph{Complementary training-time and generic inference systems}} \\
OpenVLA-OFT~\citep{kim2025oft} & \multicolumn{6}{c}{\emph{training-time (finetuning); complementary}} \\
RLinf / $\pi_{\mathrm{RL}}$~\citep{rlinf2025,pirl2025} & \multicolumn{6}{c}{\emph{training-time (online RL); complementary}} \\
ACT ensembling~\citep{zhao2023act} & none & --- & --- & --- & --- & action average $\rightarrow$ execute \\
Self-consistency~\citep{wang2023selfconsistency} & none & --- & --- & --- & --- & vote / frequency $\rightarrow$ select \\
FUDGE / twisted SMC~\citep{yang2021fudge,zhao2024twisted} & none & n.a. & --- & --- & --- & scalar potential $\rightarrow$ reweight \\
Reflexion / Voyager~\citep{shinn2023reflexion,wang2023voyager} & none & --- & --- & env-labeled & --- & feedback / memory $\rightarrow$ revise \\
\bottomrule
\end{tabularx}
\caption{Capability and controller-interface matrix. Parenthesized
success rates compare each method with a baseline reported in its own
source, on SIMPLER for V-GPS, the four-suite LIBERO average for Pre-VLA,
and LIBERO-Long for the other methods including ours. The final column shows how each method's output controls action
selection or recovery.}
\label{tab:capmatrix}
\end{table*}

\subsection{Statistical Procedures}

The procedures below describe the statistical methods.

\begin{itemize}\setlength\itemsep{1pt}
\item \textbf{Arm comparisons (episode-paired)}: two-sided exact McNemar test
      on the paired success indicators, with paired bootstrap confidence
      intervals over 10{,}000 resamples of seed-paired episodes~\citep{efron1993bootstrap}.
\item \textbf{CALVIN chain length}: two-sided paired sign-flip randomization
      tests over per-chain length differences, with 95\% paired-bootstrap
      confidence intervals from 10{,}000 resamples of complete chain pairs.
\item \textbf{Factorial interaction (episode quadruples)}: for episode $e$,
      $d_e=(Y_{e,\mathrm{verdict,gated}}-Y_{e,\mathrm{verdict,ungated}})
      -(Y_{e,\mathrm{scalar,gated}}-Y_{e,\mathrm{scalar,ungated}})$.
      Report $\bar d$ in percentage points and a 95\% paired-bootstrap CI from
      10{,}000 resamples of complete episode quadruples. The reported $p$-value
      is two-sided Monte Carlo paired sign-flip randomization (10{,}000 random
      sign assignments) for $H_0:\mathbb E[d_e]=0$.
\item \textbf{Task-level comparisons}: Wilcoxon signed-rank over the
      10 per-task paired success rates~\citep{wilcoxon1945}.
\item \textbf{Success rates}: 95\% Wilson intervals~\citep{wilson1927}.
\item \textbf{Offline top-1}: Wilson confidence interval over the 56 scorable decision groups
      (Appendix~\ref{app:verifier}); intervals as bracketed in
      Table~\ref{tab:offline}.
\item \textbf{Stable evaluation configuration}: seeds, task lists, and
      aggregation rules were documented before evaluation.
\end{itemize}

Headline paired results include the gated scalar-versus-four-way comparison
(\RTScalarGated{}\%$\to$\RTTypedGated{}\%, $p{=}\RTTypedGatedP$,
CI \RTTypedGatedCI{});
ungated scalar-versus-four-way $p{=}\RTTypedUngatedP$;
the output-by-gate interaction $\Delta_{\rm int}{=}\RTFactorInteraction{}$
pp, CI $\RTFactorInteractionCI{}$, Monte Carlo paired sign-flip $p=\RTFactorInteractionP{}$
(10{,}000 random sign assignments);
LIBERO-10 greedy-versus-four-way $p{=}\LTenMcNemarP$, CI
\LTenPairedCI{}; and CALVIN random-versus-four-way $p{=}\CalvinConfirmP$, CI
\CalvinConfirmCI{}. Tests use retained paired outcomes rather than suite
aggregates.

The ManiSkill3-SFT factorial reproduces the positive interaction pattern at
$\Delta_{\rm int}{=}\MSSFFactorialInteraction{}$ pp (95\% CI \MSSFFactorialInteractionCI; $p{=}\MSSFFactorialInteractionP$); Table~\ref{tab:ms-factorial}
reports its matched cellwise estimates.

The \DualMem{} outcome comparison is reported under its sequential protocol in Table~\ref{tab:memorymechanism}.

\subsection{Compute}

Completed experiments run on data-center GPUs (48\,GB class).
Qualitatively, the dominant costs are
privileged counterfactual evaluation and offline counterfactual collection for critic training; the
deployable arms add critic inference (a \FeatDim{}-dim MLP) per decision
on top of policy sampling, and Table~\ref{tab:latency} reports the
per-decision latency on one L40S GPU.

\subsection{Code Availability}

The code is available at \url{https://github.com/dreamkeeperhu/Pass-Critic}.
It implements the phase-semantic critic interface,
anchor-preserving selection, bounded semantic recovery,
the online-to-offline memory lifecycle, and the benchmark adapters
used in our experiments.

\section{Additional Diagnostics}
\label{app:figs}

This section collects the paper's supplemental figures. The \CalAcc{} decision
flow, the points where environment probing is allowed, and the memory
lifecycle are shown in Figures~\ref{fig:gate}, \ref{fig:traindeploy}, and
\ref{fig:memlife}, respectively.

\section{Negative and Boundary Results}
\label{app:negative}

We report three development checks that shaped the final evaluation and
prompt design, followed by the oracle gap that bounds any selector.

\paragraph{N1: The custom CALVIN harness.}
A custom harness produced \CalvinLegacyHarness{}\% subtask success for a
checkpoint that reaches \CalvinBaseChain{} average chain length in the
official loop. All reported CALVIN results therefore use the official
evaluation loop.

\paragraph{N2: Post-action features.}
Post-action rollout fields produced perfect held-out top-1 accuracy.
These fields were removed, and the final task-disjoint critic reaches
\OffVtwoBlind{}\% on the hard slice.

\paragraph{N3: Prompt mixing.}
Instruction mixing changes pairwise-$L_2$ candidate diversity by
\ProbeRTLift{} on the tested checkpoint, while free-form memory text
reduces policy performance. The final prompt therefore contains the task,
progress clause, and verdict-specific recovery instruction.

\paragraph{Oracle gap.} On RoboTwin~2.0, none of the $K{=}\KCand$ candidates
succeeds in \RTNoSuccessCand{}\% of episodes, which bounds the performance of
any selector. Greedy decoding is \RTSelectionHeadroom{} points below the
privileged best-of-$K$ oracle, and \PassCritic{} closes \RTCriticGain{} points
of this gap. Recovery raises the oracle success from \RTConfirmOracle{}\% to
\RTOracleRecovery{}\% (Appendix~\ref{app:bound}).

\paragraph{Summary.} The final evaluation uses the official CALVIN loop,
pre-action critic features, and a compact progress-conditioned prompt.
Remaining errors come from proposal support, progress estimation, critic
judgment, candidate acceptance, and exhausted recovery.

\section{Extended Method Comparison}
\label{app:extrw}

V-GPS returns a scalar action value, VLA-ATTC returns a pairwise
preference, and Pre-VLA returns safety and advantage checks. RoboMonkey
uses a scalar reward, MPCoT aggregates latent reasoning paths by learned scores, and
Sentinel-VLA returns execution-status classes. \PassCritic{} returns a
candidate-level semantic verdict together with rank and recovery risk.
The controller uses this verdict for admission and recovery, while
\DualMem{} reuses the resulting judgments across episodes.

\end{document}